\documentclass[letterpaper]{article} % DO NOT CHANGE THIS
\usepackage{aaai2027}  % DO NOT CHANGE THIS
\usepackage[hyphens]{url}  % DO NOT CHANGE THIS
\usepackage{graphicx} % DO NOT CHANGE THIS
\usepackage{natbib}  % DO NOT CHANGE THIS AND DO NOT ADD ANY OPTIONS TO IT
\usepackage{caption} % DO NOT CHANGE THIS AND DO NOT ADD ANY OPTIONS TO IT
\usepackage{algorithm}
\usepackage{algorithmic}

\usepackage[american]{babel}
\usepackage{amsthm}
\usepackage{amsmath}
\usepackage{amssymb}
\usepackage{graphicx}
\usepackage{bm}

\def \x {\bm{x}}
\def \D {\mathcal{D}}
\def \X {\mathcal{X}}
\def \Y {\mathcal{Y}}

\usepackage{newfloat}
\usepackage{listings}
\DeclareCaptionStyle{ruled}{labelfont=normalfont,labelsep=colon,strut=off} % DO NOT CHANGE THIS
\floatstyle{ruled}
\newfloat{listing}{tb}{lst}{}
\floatname{listing}{Listing}

\usepackage{booktabs}

\title{Structure-Aware Semi-Supervised Learning for Multiple Novel Classes}
\author{
    Fan Xu,
    Jin-Yuan Wu and
    Wei Gao
}
\affiliations{
    National Key Laboratory for Novel Software Technology, Nanjing University, Nanjing, China\\
    School of Artificial Intelligence, Nanjing University, Nanjing, China\\
    \{xuf, wujy, gaow\}@lamda.nju.edu.cn
}

\begin{document}

\maketitle

\begin{abstract}
How to deal with unseen novel classes has been an important problem in many real-world applications, and one feasible approach is to exploit some unlabeled data in semi-supervised learning. This work focuses on limited unlabeled data yet with a number of novel classes. We introduce the $\text{S}^2\text{MN}$, a Structure-aware Semi-supervised approach for Multiple Novel classes.  Our basic idea is to exploit some structural information from two complementary perspectives: one based on graphs derived from unlabeled data, and the other based on learned models. We integrate structural information into the joint optimization of three distinct models: a discriminative model to separate base from novel classes, and two separate classifiers dedicated to intra-classification within base and novel classes, respectively. We also take a pre-trained Vision-Language Model (VLM) as a shared backbone to initialize our models, owing to its powerful representation. We finally conduct extensive experiments to validate the effectiveness of our proposed $\text{S}^2\text{MN}$ approach.
\end{abstract}


\section{Introduction}

Traditional machine learning presumes that all possible classes are known and defined in advance.
In open learning environments~\cite{Zhou2022}, however, we may encounter some novel classes, which are absent from training but appear in testing.
For example, an autonomous driving system may encounter unseen objects on the road and must reliably recognize them for safety. Learning to handle such novel classes
is also known as open-set recognition~\cite{Scheirer:Rocha:Sapkota:Boult2013} and novel class discovery~\cite{Han:Vedaldi:Zisserman2019} in computer vision.

Recent years have witnessed increasing attention on novel classes~\cite{Scheirer:Jain:Boult2014,Geng:Huang:Chen2021}.  \citeauthor{Da:Yu:Zhou2014}~\shortcite{Da:Yu:Zhou2014} studied the decision boundary between base and novel classes under low-density assumption. \citeauthor{Bendale:Boult2016}~\shortcite{Bendale:Boult2016} and \citeauthor{Rudd:Jain:Scheirer:Boult2017}~\shortcite{Rudd:Jain:Scheirer:Boult2017} estimated the novel-class probability based on extreme value theory. \citeauthor{Mendes:Medeiros:Oliveira:Stein:Pazinato:Almeida2017}~\shortcite{Mendes:Medeiros:Oliveira:Stein:Pazinato:Almeida2017} detected novel-class samples via nearest neighbors. \citeauthor{Zhang:Zhao:Ma:Zhou2020}~\shortcite{Zhang:Zhao:Ma:Zhou2020} and \citeauthor{Shu:He:Wang:Wei:Xiang:Feng2023}~\shortcite{Shu:He:Wang:Wei:Xiang:Feng2023} derived risk estimators for this problem.  Most of these relevant studies consider only one novel class.

It is challenging to identify multiple novel classes without any auxiliary information, since we have no reliable cues to determine decision boundaries. A feasible approach is to exploit unlabeled data in semi-supervised learning.  \citeauthor{Han:Vedaldi:Zisserman2019}~\shortcite{Han:Vedaldi:Zisserman2019}  distinguished novel classes by clustering unlabeled samples, and similar approaches have been well-studied in~\cite{Vaze:Han:Vedaldi:Zisserman2022,Chiaroni:Dolz:Masud:Mitiche:BenAyed2023,Wang:Peng:Xie:Yang:Liu:Cheng2025}. For such methods, we require sufficient unlabeled data to obtain stable and accurate clusters.

Another feasible approach is to generate pseudo-labels for novel classes~\cite{Menghini:Delworth:Bach2023,Zhang:Wei:Liu:Feng2024}, where the basic idea is to leverage auxiliary information from a pre-trained vision-language model such as CLIP~\cite{Radford:Kim:Hallacy2021}.  These methods perform well with few novel classes, but their performance degrades as the novel class count increases, since pseudo-labels become less accurate owing to increased inter-class confusion.

In this work, we focus on semi-supervised learning for multiple novel classes,
where we have access to limited unlabeled data but with many novel classes.  Our objective is to achieve accurate classification across all base and novel classes.
The main contributions are summarized as follows:
\begin{itemize}
\item We construct three models on learning with multiple novel classes:
a discriminative model to distinguish between base and novel classes, and two separate classifiers, i.e., one for classifying samples within base classes while the other for those within novel classes.
Those models are initialized with a pre-trained VLM as a shared backbone, leveraging its powerful representations.

\item Our crucial idea is to exploit some structural information from two complementary perspectives: one based on graphs derived from unlabeled data, and the other based on learned models. We construct a structural graph to capture the correlations among unlabeled samples, and utilize model predictions to characterize the associations between samples and classes.

\item We propose $\text{S}^2$MN, a Structure-aware Semi-supervised approach for Multiple Novel classes, which performs an iterative optimization on our three models by using structural information. This information is captured by an importance matrix that balances two perspectives. Progressive co-evolution of models and matrix converts structural information into effective supervision.
\item We finally conduct extensive experiments to validate the effectiveness of our proposed approach. Specifically, our approach outperforms previous methods with an average accuracy improvement of 3\%, and remains effective with many novel classes or limited unlabeled data.
\end{itemize}

The rest of this work is organized as follows. Section~\ref{sec:problem settings} presents the problem setting. Section~\ref{sec:our work} introduces our S$^2$MN approach. Section~\ref{sec:relatedwork} reviews related work. Section~\ref{sec:experiments} provides extensive experiments. Section~\ref{sec:conclusion} concludes this work.

\section{Problem Setting} \label{sec:problem settings}
Let $\X$ be the input space, and the output space is given by
\[
\Y=\Y_\text{b}\cup \Y_\text{n}=\{1,2,\cdots, C_\text{b}\} \cup \{C_\text{b}+1,\cdots, C_\text{b}+C_\text{n}\} ,
\]
where $\Y_\text{b}$ and $\Y_\text{n}$ denote the sets of base and novel classes, respectively, with the former present during both training and testing and the latter appearing only at test time. Let $\D$  be a distribution over $\X\times \Y$, and denote by $\D_\X$ and $\D_\text{b}$  its marginal distributions over $\X$ and $\X\times \Y_\text{b}$, respectively.

Let $S_\text{L}=\{(\x^\text{L}_1,y_1),\ldots,(\x^\text{L}_{n},y_{n})\}$ be a labeled training dataset, where each element is drawn i.i.d. from  base-class distribution $\D_\text{b}$. We could also receive an unlabeled dataset $S_\text{U}=\{\x^\text{U}_1,\ldots,\x^\text{U}_{m}\}$ from $\D_\X$ in semi-supervised learning \cite{Laine:Aila2017,VanEngelen:Hoos2020}.

The goal is to learn a model $g\colon \X\rightarrow \Y$ from labeled data $S_\text{L}$ and unlabeled data $S_\text{U}$, which tries to minimize the classification error over distribution $\D$ as follows:
\[
R_\D(g) = \Pr_{(\x,y)\sim \D}[g(\x)\neq y] .
\]
Notice that we have no access to any labeled information of novel classes,  but need to predict novel classes in testing.

This learning setting becomes open-world prompt-tuning \cite{Zhou:Yang:Shi:Guo:Li2024} when
$S_\text{U}=\emptyset$, and it reduces to classical semi-supervised learning \cite{Chapelle:Scholkopf:Zien2006} as $\Y_\text{n}=\emptyset$. Also it is relevant to  learning with a single novel class \cite{Da:Yu:Zhou2014} for $|\Y_\text{n}|=1$. In this work, we focus on multiple novel classes, i.e.,  $|\Y_\text{n}|>1$.

We take a pre-trained Vision-Language Model (VLM), e.g., CLIP \cite{Radford:Kim:Hallacy2021}, as the backbone, following previous studies on multiple novel classes \cite{Khattak:Rasheed:Maaz:Khan:Khan2023,Menghini:Delworth:Bach2023,Zhou:Yang:Shi:Guo:Li2024}, which could classify specified classes solely from their textual class names without requiring training data.

A VLM consists of a visual encoder $v\colon\X\to\mathbb{R}^d$ and a textual encoder $t\colon\mathcal{T}\to\mathbb{R}^d$,
which map image and text data into a shared embedding space,
respectively. Here, $\mathcal{T}$ denotes the space of text data.
We define the prediction probability of class $y$ w.r.t. a candidate subset $\Y'\subseteq \Y$ as:
\begin{equation} \label{eq:vlm_prediction}
\Pr(y\mid \x)=\frac{\exp(\operatorname{sim}(v(\x),t(c_y))/\tau)}
{\sum_{y'\in\Y'}\exp(\operatorname{sim}(v(\x),t(c_{y'}))/\tau)},
\end{equation}
where $\operatorname{sim}(\cdot,\cdot)$ denotes the cosine similarity function,  $c_y\in\mathcal{T}$ is the text description of class $y\in\Y$, and $\tau\in\mathbb{R}^+$ is the temperature parameter.

For positive integer $k$, we denote by $\langle \bm u,\bm v\rangle=\bm u^\top\bm v$ the inner product of two vectors $\bm u,\bm v\in\mathbb{R}^k$.  Denote by $[k]=\{1,2,\cdots,k\}$, and define the simplex $\Delta_k$ as
{\small
\[
\{(p_1,p_2,\cdots,p_k)\colon p_1+p_2+\cdots+p_k=1,p_i\geq0 \text{ for }i\in[k] \}.
\]
}

\section{Our Work} \label{sec:our work}
This section begins with motivations from empirical studies, and then introduces our $\text{S}^2$MN approach on semi-supervised learning for multiple novel classes, followed by some detailed implementation.

\subsection{Motivations}

\begin{figure}[t]
\includegraphics[width=0.49\columnwidth]{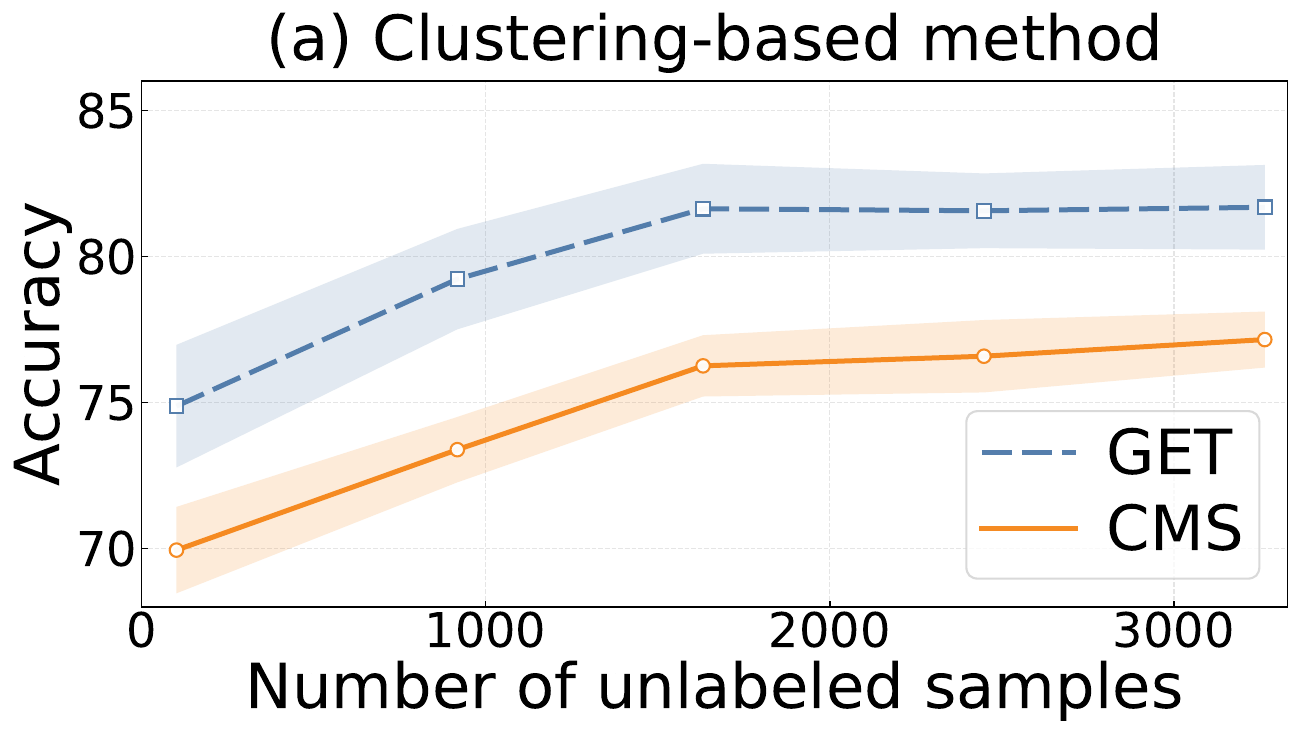}
\includegraphics[width=0.49\columnwidth]{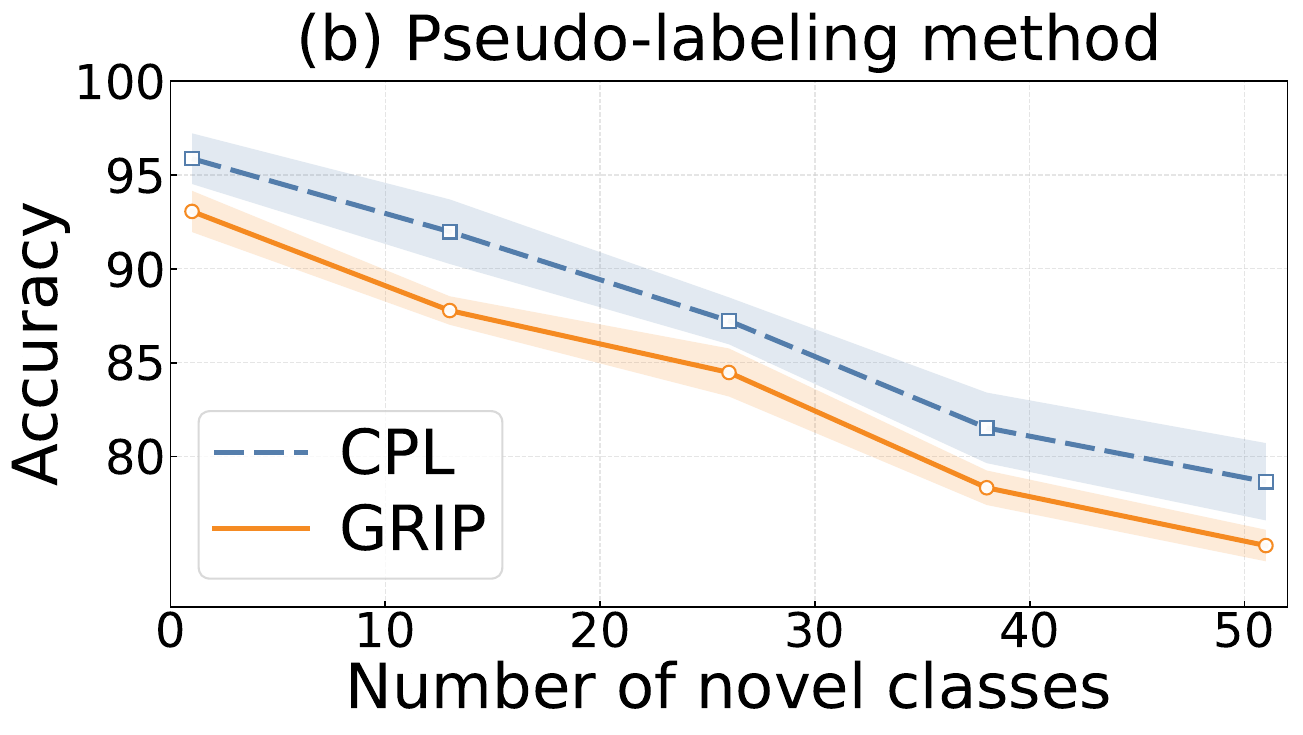}
\caption{Performance of previous semi-supervised methods under different amounts of unlabeled data (left) and different numbers of novel classes (right).}
\label{fig:motivation:1}
\end{figure}

One feasible approach in semi-supervised learning is to leverage unlabeled data through clustering for novel classes ~\cite{Han:Vedaldi:Zisserman2019,Vaze:Han:Vedaldi:Zisserman2022,Wen:Zhao:Qi2023,Wang:Peng:Xie:Yang:Liu:Cheng2025}, which fundamentally relies on the assumptions of reliable cluster structures and non-overlapping decision boundaries among novel classes. As shown in  Figure~\ref{fig:motivation:1}(left) on dataset Flowers102~\cite{Nilsback:Zisserman2008}, it is evident that two recent methods, CMS~\cite{Choi:Kang:Cho2024} and GET \cite{Wang:Peng:Xie:Yang:Liu:Cheng2025}, fail to yield competitive results when the unlabeled data are insufficient to train robust and accurate clusters.

Another alternative approach is to generate pseudo-labels for  novel classes~\cite{Menghini:Delworth:Bach2023,Zhang:Wei:Liu:Feng2024}, which considers auxiliary information from a pre-trained vision-language model like CLIP~\cite{Radford:Kim:Hallacy2021}. Relevant methods generally perform well on a small number of novel classes, while the performance drops substantially as the novel class count increases from 10 to 50. This trend is illustrated in Figure~\ref{fig:motivation:1}(right), which shows the results of GRIP ~\cite{Menghini:Delworth:Bach2023} and CPL~\cite{Zhang:Wei:Liu:Feng2024} on dataset Flowers102.

\begin{figure*}[t]
\begin{center}
\centerline{\includegraphics[width=\textwidth]{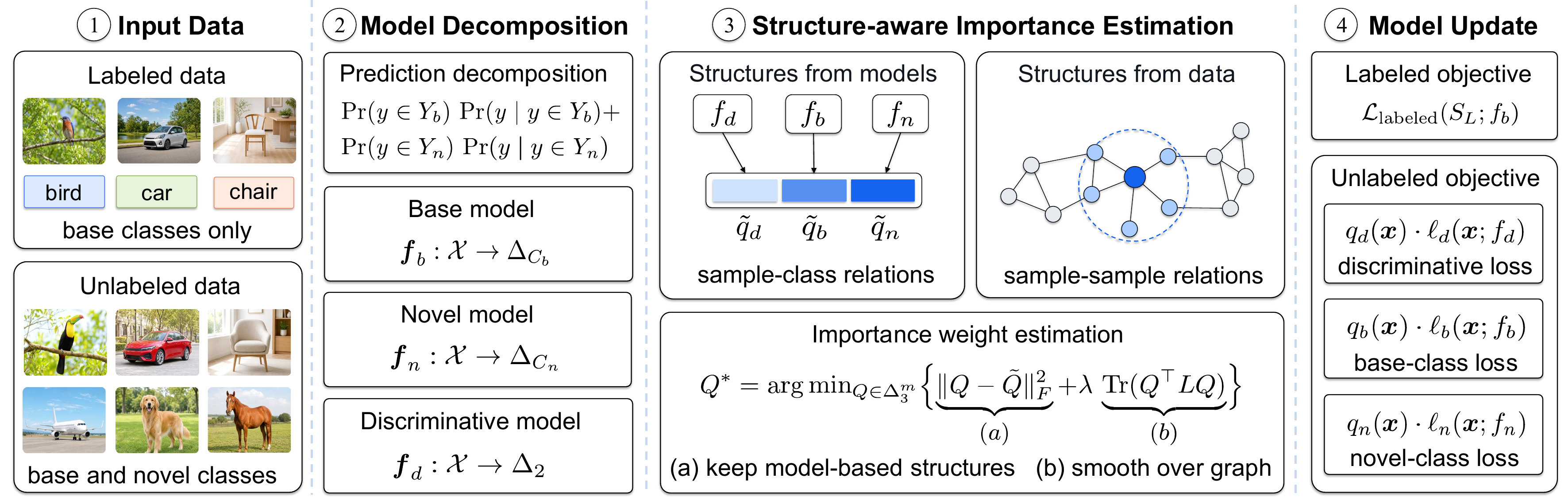}}
\caption{Overview of our proposed $\text{S}^2$MN approach. }\label{fig:model_arch}
\end{center}
\end{figure*}

\subsection{Our $\text{S}^2$MN Approach}

This work focuses on a number of novel classes with a limited amount of unlabeled data, and our basic idea is to exploit complementary structural information from unlabeled data and  model predictions.  The former constructs a structural graph to capture the correlations among unlabeled samples, while the latter utilizes model predictions to characterize the associations between samples and classes.

We begin with the following decomposition based on the law of total probability \cite{Bertsekas:Tsitsiklis2008} as
\begin{multline} \label{eq:decomposition}
\Pr(y\mid \x)=\Pr(y\in\Y_\text{b}\mid \x)\,\Pr(y\mid \x,\, y\in \Y_\text{b}) \\
+\Pr(y\in\Y_\text{n}\mid \x)\,\Pr(y\mid \x,\, y\in \Y_\text{n}) ,
\end{multline}
where $\Pr(y\in\Y_\text{b}\mid \x)+\Pr(y\in\Y_\text{n}\mid \x)=1$.  This motivates us to consider three probabilistic models:
\begin{itemize}
\item Base model
$\bm f_\text{b}\colon\X\rightarrow\Delta_{C_\text{b}}$ over base classes $\Y_\text{b}$,
\[
\bm f_\text{b}(\x)=(f_{\text{b},1}(\x),f_{\text{b},2}(\x),\ldots, f_{\text{b},C_\text{b}}(\x));
\]
\item Novel model $\bm f_\text{n}\colon\X\rightarrow\Delta_{C_\text{n}}$ over novel classes $\Y_\text{n}$,
\[
\bm f_\text{n}(\x)=(f_{\text{n},C_\text{b}+1}(\x),f_{\text{n},C_\text{b}+2}(\x),\ldots, f_{\text{n},C_\text{b}+C_\text{n}}(\x));
\]
\item Discriminative model $\bm f_\text{d}\colon\X\rightarrow\Delta_{2}$ with
\[
\bm f_\text{d}(\x) = (f_{\text{d},\text{b}}(\x),f_{\text{d},\text{n}}(\x)).
\]
\end{itemize}
Therefore, the final prediction is given by
{\small
\begin{equation*}
\text{S}^2\text{MN}(\x)=
\begin{cases}
\mathop{\arg\max}_{y\in\Y_\text{b}} f_{\text{b},y}(\x)
& \text{if } f_{\text{d},\text{b}}(\x)\geq f_{\text{d},\text{n}}(\x),\\[2mm]
\mathop{\arg\max}_{y\in\Y_\text{n}} f_{\text{n},y}(\x)
& \text{otherwise}.
\end{cases}
\end{equation*}
}

\subsubsection{Learning from labeled data.}
We consider the common cross entropy loss for labeled data $S_\text{L}$ \cite{Goodfellow:Bengio:Courville2016}, and introduce the loss function for the base model $f_\text{b}$ over base-class samples  $S_\text{L}$ as follows:
\begin{equation}\label{eq:label}
\mathcal L_{\text{lab}}(S_\text{L};f_\text{b}) = -\frac{1}{n}
\sum_{(\x,y)\in S_\text{L}} \log (f_{\text{b},y}(\x)) \ .
\end{equation}

\subsubsection{Learning from unlabeled data.} We could study more complex and essential correlations in unlabeled data, since each unlabeled instance may have different importance  on the construction of three models $f_\text{b}$, $f_\text{n}$ and $f_\text{d}$. For example, a base-class instance naturally has different importance on base and novel models. Hence, we consider
\[
\bm{q}(\x)=(q_\text{d}(\x), q_\text{b}(\x), q_\text{n}(\x))^\top
\]
to characterize different importance over different models of an instance $\x$. Given unlabeled sample $S_\text{U}$, we have the importance weight matrix 
\begin{equation}\label{impormatrix}
Q=(\bm q(\x_1^\text{U}),\ldots,\bm q(\x_{m}^\text{U}))^\top\ .
\end{equation}
Let $\ell_\text{d}(\cdot,\cdot)$, $\ell_\text{b}(\cdot,\cdot)$ and $\ell_\text{n}(\cdot,\cdot)$ be loss functions for the three models $f_\text{d}$, $f_\text{b}$ and $f_\text{n}$, respectively. For unlabeled instance $\x\in S_\text{U}$, we denote its loss vector as
\[
\bm{l}(\x)=(\ell_\text{d}(\x;f_\text{d}),\ell_\text{b}(\x;f_\text{b}),\ell_\text{n}(\x;f_\text{n}))^\top.
\]
We then have the total loss for unlabeled data $S_\text{U}$ as
\begin{equation} \label{eq:unlabeled}
\mathcal{L}_{\text{unlab}}(S_\text{U};f_\text{d},f_\text{b},f_\text{n},Q)
=\frac{1}{m}\sum_{\x\in S_\text{U}}\left\langle\bm{q}(\x), \bm{l}(\x)\right\rangle.
\end{equation}
Such a strategy has been well-studied in semi-supervised learning \cite{Guo:Zhang:Yuan:Li:Zhou2020,Sohn:Berthelot:Carlini:Zhang:Zhang:Raffel:Cubuk:Kurakin:Li2020,Rizve:Duarte:Rawat:Shah2021,Zhang:Wang:Hou:Wu:Wang:Okumura:Shinozaki2021,Chen:Tao:Fan:Wang:Wang:Schiele:Xie:Raj:Savvides2023}.

Hence, it remains one problem on how to select different importance weights $q_\text{d}(\x)$, $q_\text{b}(\x)$ and $q_\text{n}(\x)$ for unlabeled instance $\x$. In this work, we explore structural information from two perspectives: one based on graphs derived from unlabeled data, and the other based on learned models. The rest of this section focuses on these two perspectives.

\subsubsection{Structural graph constructed from unlabeled data.} We exploit unlabeled samples near the boundary between base and novel classes, which are informative and beneficial for training the discriminative model $f_\text{d}$~\cite{Sohn:Berthelot:Carlini:Zhang:Zhang:Raffel:Cubuk:Kurakin:Li2020}. Our basic idea is to construct a graph among unlabeled data to capture such structural information.

Let $\bm{r}_i$ be the feature representation of the unlabeled instance $\x_i^\text{U}\in S_\text{U}$ based on the backbone model as auxiliary information. We consider the cosine similarity
\[
\operatorname{sim}(\bm{r}_i,\bm{r}_j)=\frac{\left\langle\bm{r}_i,\bm{r}_j\right\rangle}{\|\bm{r}_i\|_2 \|\bm{r}_j\|_2},
\]
which essentially  measures the similarity between unlabeled instances $\x_i^\text{U}$  and $\x_j^\text{U}$. We also define the $k$-nearest-neighbor set of the $i$-th instance w.r.t. the cosine similarity as follows:
\[
\mathcal N_k(i)=\{k \text{ closest instances in } S_\text{U} \text{ w.r.t. }  \operatorname{sim}(\bm{r}_i,\bm{r}_j)\} \ .
\]
Let $\mathcal{V}=\{v_1,v_2,\cdots,v_{|S_\text{U}|}\}$ be a set of nodes, where node $v_i\in\mathcal V$ corresponds to the unlabeled instance $\x_i^\text{U}\in S_\text{U}$. Then, we construct our graph for unlabeled data $S_\text{U}$ as
\begin{equation}
\label{eq:graph_construction}
\mathcal{G}=(\mathcal{V},{W})\ \text{ with }\ {W}=\{W_{ij}\}_{i,j\in[m]}\ ,
\end{equation}
where the edge weight $W_{i,j}$ is given by
{\small
\begin{equation*}
W_{ij}
=
\begin{cases}
\max\{0, \operatorname{sim}(\bm r_i,\bm r_j)\}
& \text{if } \x_j\in\mathcal N_k(i) \text{ or } \x_i\in\mathcal N_k(j)  \\
0  & \text{otherwise}.
\end{cases}
\end{equation*}
}
We keep informative relations by $k$ nearest neighbors.
From graph $\mathcal G=(\mathcal{V},{W})$, we have its graph Laplacian
\begin{equation}
\label{eq:graph_laplacian}
 L=D-W \ ,
\end{equation}
where  the diagonal degree matrix $D$  is given by
\[
D=\operatorname{diag}(d_1,\ldots,d_{m}) \text{ with }d_i=\sum_{j=1}^{m}W_{ij}\ .
\]
The graph Laplacian could capture some local structures of graph data as in previous semi-supervised learning \cite{Zhou:Bousquet:Lal:Weston:Scholkopf2003,Belkin:Niyogi:Sindhwani2006}.

\subsubsection{Structural information estimated from models.} We could extract some useful information from trained models, since their predictions generally reflect the instance-class relationships, as  adopted widely in semi-supervised learning \cite{Sohn:Berthelot:Carlini:Zhang:Zhang:Raffel:Cubuk:Kurakin:Li2020,Rizve:Duarte:Rawat:Shah2021}.

For each unlabeled instance $\x\in S_\text{U}$, we could consider its importance for the discriminative model $f_\text{d}$ as
\begin{equation}\label{eq:prior_weight:q_d}
\tilde q_\text{d}(\x) =
1-\left|
f_{\text{d},\text{b}}(\x)
-
f_{\text{d},\text{n}}(\x)
\right| \ .
\end{equation}
Intuitively, an unlabeled instance is more informative when it lies closer to the boundary between base and novel classes.

We also consider its importance for the base model $f_\text{b}$ as
\begin{equation}\label{eq:prior_weight:q_b}
\tilde q_\text{b}(\x)=f_{\text{d},\text{b}}(\x)\max_{y\in\Y_\text{b}} f_{\text{b},y}(\x),
\end{equation}
i.e., an unlabeled instance is more reliable for $f_\text{b}$ when both $f_\text{d}$ and $f_\text{b}$ make more confident predictions on base classes.

We define its importance for the novel model similarly as
\begin{equation}\label{eq:prior_weight:q_n}
\tilde q_\text{n}(\x)=f_{\text{d},\text{n}}(\x)\max_{y\in\Y_\text{n}} f_{\text{n},y}(\x).
\end{equation}

From Eqns.~\eqref{eq:prior_weight:q_d}-\eqref{eq:prior_weight:q_n}, we get the normalized importance vector for instance $\x\in S_\text{U}$ as
\[
\tilde{\bm q}(\x)=\frac{\left(\tilde q_\text{d}(\x), \tilde q_\text{b}(\x), \tilde q_\text{n}(\x)\right)^\top}{\tilde q_\text{d}(\x)+ \tilde q_\text{b}(\x)+\tilde q_\text{n}(\x)} \in \Delta_3.
\]
This yields the matrix over unlabeled data $S_\text{U}$ as
\begin{equation} \label{eq:tilde_q}
\widetilde Q=
(\tilde{\bm q}(\x_1^\text{U}),\ldots,
\tilde{\bm q}(\x_{m}^\text{U}))^\top
\in \Delta_3^{m} \ .
\end{equation}

\medskip

\subsubsection{Our framework.}

Based on graph Laplacian $L$ from unlabeled data and importance matrix $\widetilde Q$ from models, we now present our main optimization as follows:
\begin{equation}\label{eq:total:loss}
\min_{f_\text{d},f_\text{b},f_\text{n}}\left\{\mathcal L_{\text{lab}}(S_\text{L};f_\text{b})
+ \mathcal L_{\text{unlab}}(S_\text{U};f_\text{d},f_\text{b},f_\text{n},Q^\ast)\right\},
\end{equation}
where $\mathcal L_{\text{lab}}(\cdot;\cdot)$ and $\mathcal L_{\text{unlab}}(\cdot;\cdot)$ are given by Eqns.~\eqref{eq:label} and \eqref{eq:unlabeled}, respectively, and the matrix $Q^\ast$ satisfies
\begin{equation}\label{eq:role_estimation}
Q^\ast = \mathop{\arg\min}_{Q\in \Delta_3^{m}}\left\{ \|Q - \widetilde{Q}\|_F^2
+ \lambda \operatorname{Tr}(Q^\top LQ)\right\}.
\end{equation}

Here, we consider the  trade-off between the correlations from models and those from structural graph over unlabeled data with a parameter $\lambda>0$.  The former term preserves the importance derived from model predictions. The latter propagates such information over the structural graph among unlabeled samples, and assigns similar importance weights to neighboring samples. It is helpful to reduce the effect of some individual noisy instances.

Figure~\ref{fig:model_arch} illustrates our \textit{Structure-aware Semi-supervised approach for Multiple Novel classes}, termed $\text{S}^2$MN, which jointly learns three distinct models by exploiting structural information from unlabeled data and learned models.

\subsection{Optimization Algorithm}

We focus on the minimization of Eqn.~\eqref{eq:total:loss} subject to the constraint in Eqn.~\eqref{eq:role_estimation} in this section, where the importance matrix $Q^\ast$ serves  as the crucial link between them. We take an iterative alternating strategy to optimize the matrix $Q^\ast$ and three models $f_\text{d}$, $f_\text{b}$ and $f_\text{n}$, separately.

\subsubsection{Optimization on importance matrix.}

Given unlabeled data $S_\text{U}$, we could construct the graph $\mathcal G$ from Eqn.~\eqref{eq:graph_construction} and initialize the importance matrix $\widetilde Q$ from Eqn.~\eqref{eq:tilde_q} according to the three models $f_\text{b}$, $f_\text{n}$ and $f_\text{d}$.

For the importance matrix $Q^\ast$, we present the first-order optimality condition \cite{Boyd:Vandenberghe2004} as
\begin{equation} \label{eq:first_order_optimality}
(I+\lambda L)Q^\ast=\widetilde Q.
\end{equation}
We take an iterative optimization to solve $Q^\ast$, rather than matrix inversion, because of the high computational cost.

From Eqns.~\eqref{eq:graph_laplacian} and \eqref{eq:first_order_optimality}, we have, for every $i\in [m]$,
\[
(1+\lambda D_{ii})\bm q^\ast(\x_i^\text{U})
=
\widetilde{\bm q}(\x_i^\text{U})
+
\lambda\sum_{j=1}^{m}W_{ij}\bm q^\ast(\x_j^\text{U}) .
\]
This presents a fixed-point expression, which can be solved by
Jacobi iteration~\cite{saad2003}. We perform the following update in $R$ iterations, with $\bm q^{(0)}(\x_i^\text{U})=\widetilde{\bm q}(\x_i^\text{U})$,
\begin{equation}
\label{eq:role_update}
\bm q^{(r+1)}(\x_i^\text{U})
=
\frac{
\widetilde{\bm q}(\x_i^\text{U})
+
\lambda\sum_{j=1}^{m}W_{ij}\bm q^{(r)}(\x_j^\text{U})
}{
1+\lambda\sum_{j=1}^{m}W_{ij}
} \ .
\end{equation}
It follows that $\bm q^{(r+1)}(\x_i^\text{U})\in \Delta_3$ for $r\in[R-1]$, and we finally have the importance matrix
\[
Q^\ast=
(\bm q^{(R)}(\x_1^\text{U}),\ldots, \bm q^{(R)}(\x_{m}^\text{U}))^\top.
\]

\subsubsection{Model optimization.}

We first exploit pseudo-labels for our model optimization, as done in previous work on semi-supervised learning~\cite{Laine:Aila2017,Chen:Tao:Fan:Wang:Wang:Schiele:Xie:Raj:Savvides2023,Menghini:Delworth:Bach2023,Zhang:Wei:Liu:Feng2024}. For the discriminative model $f_\text{d}$, we consider the tendency of $\x_i^\text{U}$ towards base classes as
\[
\widehat t_i
=
\frac{\tilde q_\text{b}(\x_i^\text{U})}
{\tilde q_\text{b}(\x_i^\text{U})+\tilde q_\text{n}(\x_i^\text{U})},
\]
where $\tilde q_\text{b}(\x_i^\text{U})$ and $\tilde q_\text{n}(\x_i^\text{U})$ are importance weights for base and novel classes,
respectively, as defined in Eqns.~\eqref{eq:prior_weight:q_b}-\eqref{eq:prior_weight:q_n}.

We also take predictive distributions from the base and novel models as soft pseudo-labels for instance $\x_i^\text{U}$, i.e.,
{\small
\begin{eqnarray*}
\widehat{\bm y}_{\text{b},i}
&=& (f_{\text{b},1}(\x_i^\text{U}),f_{\text{b},2}(\x_i^\text{U}),\ldots, f_{\text{b},C_\text{b}}(\x_i^\text{U}))^\top,\\
\widehat{\bm y}_{\text{n},i}
&=&(f_{\text{n},C_\text{b}+1}(\x_i^\text{U}),f_{\text{n},C_\text{b}+2}(\x_i^\text{U}),\ldots, f_{\text{n},C_\text{b}+C_\text{n}}(\x_i^\text{U}))^\top.
\end{eqnarray*}
}
We will keep those soft pseudo-labels $\widehat t_i$, $\widehat{\bm y}_{\text{b},i}$ and $\widehat{\bm y}_{\text{n},i}$ fixed during the model update.

\begin{algorithm}[t]
\caption{Our $\text{S}^2$MN Approach}
\label{alg:s2mn}
\textbf{Input:} Labeled data $S_\text{L}$, unlabeled data $S_\text{U}$, a pre-trained VLM,
parameters $T,k,\lambda,R$.\\
\textbf{Output:} $f_\text{d}$, $f_\text{b}$, and
$f_\text{n}$.
\begin{algorithmic}[1]
\STATE Initialize $f_\text{d}$, $f_\text{b}$ and $f_\text{n}$ based on the pre-trained VLM;
\FOR{$t=1$ to $T$}
\STATE Build graph $\mathcal G$ over $S_\text{U}$ based on Eqn.~\eqref{eq:graph_construction} and calculate its graph Laplacian $L$ by Eqn.~\eqref{eq:graph_laplacian};
\STATE Construct importance matrix $\widetilde Q$ from three models $f_\text{b}$, $f_\text{n}$ and $f_\text{d}$ based on Eqn.~\eqref{eq:tilde_q};
\STATE Calculate the optimal importance matrix $Q^\ast$ with fixed-point iteration by Eqn.~\eqref{eq:role_update};
\STATE Calculate soft pseudo-labels $\widehat t_i$, $\widehat{\bm y}_{\text{b},i}$ and $\widehat{\bm y}_{\text{n},i}$
for each unlabeled instance $\x_i^\text{U}$ based on current models;
\STATE Update all three models by optimizing Eqn.~\eqref{eq:model_optimization} with stochastic gradient descent;
\ENDFOR
\end{algorithmic}
\end{algorithm}

We consider the standard cross-entropy loss $\mathcal L_{\text{lab}}(S_\text{L};f_\text{b})$ for the base model in Eqn.~\eqref{eq:label}. For each unlabeled instance $\x$, we consider soft cross-entropy loss \cite{Goodfellow:Bengio:Courville2016} for the discriminative model $f_\text{d}$ as:
\[
\ell_\text{d}(\x_i^\text{U};f_\text{d})
=
-\widehat t_i \log f_{\text{d},\text{b}}(\x_i^\text{U})
-
(1-\widehat t_i)\log f_{\text{d},\text{n}}(\x_i^\text{U}),
\]
which could reduce the influence of incorrect hard pseudo-labels \cite{Laine:Aila2017,Chen:Tao:Fan:Wang:Wang:Schiele:Xie:Raj:Savvides2023}.

For the base model $f_\text{b}$ and novel model $f_\text{n}$, we also consider the respective soft cross-entropy losses as follows:
\begin{eqnarray*}
\ell_\text{b}(\x_i^\text{U};f_\text{b})&=& -\sum_{y\in\Y_\text{b}}\widehat y_{\text{b},i,y}\log f_{\text{b},y}(\x_i^\text{U}), \\
\ell_\text{n}(\x_i^\text{U};f_\text{n})&=& -\sum_{y\in\Y_\text{n}}\widehat y_{\text{n},i,y}\log f_{\text{n},y}(\x_i^\text{U}).
\end{eqnarray*}
We get the final training objective
\begin{equation}
\label{eq:model_optimization}
\mathcal L_{\text{lab}}(S_\text{L};f_\text{b})
+
\mathcal L_{\text{unlab}}
(S_\text{U};f_\text{d},f_\text{b},f_\text{n},Q^\ast),
\end{equation}
where the unlabeled loss in Eqn.~\eqref{eq:unlabeled} is given by
\[
\mathcal{L}_{\text{unlab}}(S_\text{U};f_\text{d},f_\text{b},f_\text{n},Q)
=\frac{1}{m}\sum_{\x\in S_\text{U}}\left\langle\bm{q}(\x), \bm{l}(\x)\right\rangle
\]
with $\bm{l}(\x)=(\ell_\text{d}(\x;f_\text{d}),\ell_\text{b}(\x;f_\text{b}),\ell_\text{n}(\x;f_\text{n}))^\top$. 

We solve this optimization by stochastic gradient descent \cite{Goodfellow:Bengio:Courville2016}, and Algorithm~\ref{alg:s2mn} presents more details on our  $\text{S}^2$MN approach. In practice, we apply different data augmentations during pseudo-label generation and model optimization to provide a consistency learning signal as in~\cite{Sohn:Berthelot:Carlini:Zhang:Zhang:Raffel:Cubuk:Kurakin:Li2020,Xie:Dai:Hovy:Luong:Le2020}.

We take a pre-trained VLM defined by Eqn.~\eqref{eq:vlm_prediction} as the shared backbone to initialize our three models $f_\text{d}$, $f_\text{b}$, and $f_\text{n}$, following~\cite{Menghini:Delworth:Bach2023,Zhang:Wei:Liu:Feng2024,Zhou:Yang:Shi:Guo:Li2024}, thereby leveraging its powerful representations. We freeze the image and text encoders and optimize the learnable prompts for efficient fine-tuning with limited data \cite{Zhou:Yang:Loy:Liu2022,Khattak:Rasheed:Maaz:Khan:Khan2023}.

{\renewcommand{\arraystretch}{1.35}
\setlength{\tabcolsep}{4.5pt}
\begin{table*}[t]
\begin{center}
\begingroup
\small % 9pt, scaled to 8.4pt below.
\scalebox{0.933333}{%
\begin{tabular}{lccccccccc}
\toprule
Dataset & Our approach & GET & GMoP & CMS & CPL & DeCoOp & GRIP & SimGCD & PIM \\
\midrule
ImageNet & \textbf{70.54$\pm$0.28} & 65.14$\pm$0.73 & 67.91$\pm$0.09 & 38.20$\pm$0.60 & 69.48$\pm$0.18 & 69.64$\pm$0.05 & 66.78$\pm$0.29 & 34.01$\pm$0.37 & 33.96$\pm$0.08 \\
Caltech101 & \textbf{95.89$\pm$0.46} & 94.33$\pm$0.43 & 93.59$\pm$0.18 & 83.19$\pm$1.25 & 87.48$\pm$2.33 & 94.41$\pm$0.02 & 93.40$\pm$0.61 & 87.32$\pm$0.34 & 90.67$\pm$0.30 \\
OxfordPets & \textbf{93.14$\pm$0.11} & 90.21$\pm$0.57 & 89.80$\pm$0.69 & 72.65$\pm$2.56 & 91.45$\pm$0.63 & 88.80$\pm$0.59 & 86.40$\pm$1.88 & 82.48$\pm$1.33 & 77.72$\pm$0.91 \\
StanfordCars & \textbf{76.16$\pm$0.70} & 71.64$\pm$1.34 & 68.65$\pm$0.45 & 52.32$\pm$1.83 & 69.64$\pm$0.14 & 69.55$\pm$0.11 & 67.34$\pm$1.69 & 52.99$\pm$1.38 & 51.55$\pm$0.19 \\
Flowers102 & \textbf{85.64$\pm$1.51} & 81.63$\pm$1.54 & 77.98$\pm$0.21 & 76.25$\pm$1.05 & 78.66$\pm$2.06 & 78.84$\pm$0.29 & 75.26$\pm$0.84 & 73.89$\pm$0.76 & 64.79$\pm$0.80 \\
Food101 & \textbf{86.69$\pm$0.18} & 85.96$\pm$0.09 & 85.73$\pm$0.08 & 58.53$\pm$0.94 & 82.31$\pm$0.65 & 85.87$\pm$0.08 & 85.56$\pm$0.58 & 68.14$\pm$2.36 & 69.00$\pm$0.78 \\
Aircraft & \textbf{33.22$\pm$0.29} & 32.10$\pm$3.79 & 25.78$\pm$0.32 & 29.27$\pm$0.50 & 27.18$\pm$1.60 & 25.30$\pm$0.35 & 22.63$\pm$2.47 & 22.30$\pm$0.17 & 27.47$\pm$0.46 \\
SUN397 & \textbf{72.16$\pm$0.21} & 69.25$\pm$0.37 & 66.44$\pm$0.08 & 55.34$\pm$0.52 & 71.07$\pm$0.09 & 69.35$\pm$0.06 & 67.41$\pm$0.55 & 46.73$\pm$0.82 & 39.50$\pm$0.28 \\
DTD & \textbf{60.56$\pm$1.87} & 56.40$\pm$0.80 & 47.46$\pm$0.50 & 55.71$\pm$1.25 & 56.37$\pm$0.74 & 52.23$\pm$1.64 & 51.46$\pm$1.94 & 52.48$\pm$2.07 & 48.11$\pm$0.38 \\
EuroSAT & \textbf{81.74$\pm$1.81} & 77.62$\pm$2.37 & 53.68$\pm$2.53 & 64.02$\pm$4.30 & 80.50$\pm$4.33 & 62.82$\pm$0.56 & 64.95$\pm$5.11 & 53.60$\pm$5.16 & 80.83$\pm$5.20 \\
UCF101 & \textbf{79.80$\pm$0.30} & 76.98$\pm$0.74 & 71.48$\pm$0.32 & 64.67$\pm$1.37 & 75.66$\pm$1.22 & 72.13$\pm$0.58 & 67.29$\pm$0.70 & 63.89$\pm$2.86 & 65.22$\pm$0.82 \\
\midrule
Average & \textbf{75.96} & 72.84 & 68.05 & 59.10 & 71.80 & 69.90 & 68.04 & 57.98 & 58.98 \\
\bottomrule
\end{tabular}%
}
\caption{Experimental comparisons of accuracy (mean$\pm$std) over 11 datasets, and the best performance is highlighted in bold.}\label{table:main_results}
\endgroup
\end{center}
\end{table*}
}
\begin{figure*}[t!]
\includegraphics[width=7in]{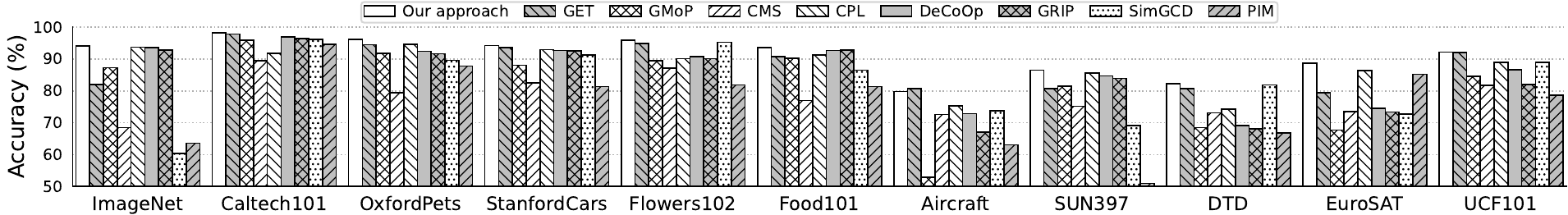}
\caption{Experimental comparisons of binary classification accuracy between base and novel classes.}
\label{pic:comparison:binaryacc}
\end{figure*}

\section{Related Work} \label{sec:relatedwork}
Novel-class learning has received considerable attention in both machine learning and computer vision. Early studies detected novel-class instances by measuring their distance to base classes~\cite{Scheirer:Rocha:Sapkota:Boult2013,Scheirer:Jain:Boult2014}. Subsequently,
\citeauthor{Bendale:Boult2016}~\shortcite{Bendale:Boult2016} and \citeauthor{Rudd:Jain:Scheirer:Boult2017}~\shortcite{Rudd:Jain:Scheirer:Boult2017} further studied novel classes based on deep neural networks and extreme value theory.
\citeauthor{Neal:Olson:Fern:Wong:Li2018}~\shortcite{Neal:Olson:Fern:Wong:Li2018}
generated counterfactual images to detect novel instances.

One effective approach is to leverage unlabeled data to learn novel classes. For example,
\citeauthor{Da:Yu:Zhou2014}~\shortcite{Da:Yu:Zhou2014} studied the boundary of novel classes with unlabeled data. \citeauthor{Zhang:Zhao:Ma:Zhou2020}~\shortcite{Zhang:Zhao:Ma:Zhou2020} derived an unbiased risk estimator based on unlabeled data, and \citeauthor{Shu:He:Wang:Wei:Xiang:Feng2023}~\shortcite{Shu:He:Wang:Wei:Xiang:Feng2023} also generalized it to arbitrary losses. Various deep learning methods studied novel classes via sample reweighting~\cite{Guo:Zhang:Yuan:Li:Zhou2020}, curriculum learning~\cite{Yu:Ikami:Irie:Aizawa2020} and consistency regularization~\cite{Saito:Kim:Saenko2021}. Relevant studies are restricted to the scenario of a single novel class.

For multiple novel classes, one popular strategy is to cluster unlabeled data. 
\citeauthor{Han:Vedaldi:Zisserman2019}~\shortcite{Han:Vedaldi:Zisserman2019} extended
knowledge from base classes to guide clustering. Later studies explored ranking statistics~\cite{Han:Rebuffi:Ehrhardt:Vedaldi:Zisserman2020}, knowledge distillation~\cite{Zhao:Han2021}, information theory~\cite{Chiaroni:Dolz:Masud:Mitiche:BenAyed2023}  and
contrastive learning~\cite{Wen:Zhao:Qi2023,Choi:Kang:Cho2024}. Recent studies also exploited semantic information from stronger pre-trained models~\cite{Liu:Yang:Gao:Li:Zhang:Gowda:Lu2026,Zheng:Pu:Li:Sebe:Zhong2024}.

In recent years, vision-language models (VLMs) have been widely adopted for novel class learning, owing to their powerful joint representations of images and texts.  Several studies have explored fine-tuning strategies for VLMs to classify novel classes \cite{Zhou:Yang:Loy:Liu2022,Khattak:Rasheed:Maaz:Khan:Khan2023}. \citeauthor{Menghini:Delworth:Bach2023}~\shortcite{Menghini:Delworth:Bach2023} and \citeauthor{Zhang:Wei:Liu:Feng2024}~\shortcite{Zhang:Wei:Liu:Feng2024} proposed semi-supervised methods to classify novel classes with VLMs.
\citeauthor{Zhou:Yang:Shi:Guo:Li2024}~\shortcite{Zhou:Yang:Shi:Guo:Li2024} incorporated OOD detection into VLMs to classify novel classes, and \citeauthor{Hua:Xu:Yang:Wang:Bao:Huang2025}~\shortcite{Hua:Xu:Yang:Wang:Bao:Huang2025} further employed AUC optimization to detect novel classes. \citeauthor{Wang:Peng:Xie:Yang:Liu:Cheng2025}~\shortcite{Wang:Peng:Xie:Yang:Liu:Cheng2025} also
exploited VLMs to improve clustering performance over novel classes.

Graphs have been widely used for label propagation~\cite{Iscen:Tolias:Avrithis:Chum2019,Pukdee:Sam:Balcan:Ravikumar2023} and feature learning~\cite{Zheng:You:Huang:Luo:Wang:Qian:Xu2023,Liu:Han:Tu:Wang:Wu:Cheng2025} on unlabeled data. In this work, we propose a new graph-based method to model the relations between unlabeled samples and different learning tasks.

\section{Experiments} \label{sec:experiments}
We evaluate our S$^2$MN approach on 11 benchmark datasets: ImageNet~\cite{Deng:Dong:Socher:Li:Li:Li:2009}, Caltech101~\cite{Li:Fergus:Perona2004}, OxfordPets~\cite{Parkhi:Vedaldi:Zisserman:Jawahar2012}, StanfordCars~\cite{Krause:Stark:Deng:Fei-Fei2013}, Flowers102~\cite{Nilsback:Zisserman2008}, Food101~\cite{Bossard:Guillaumin:VanGool2014}, Aircraft~\cite{Maji:Rahtu:Kannala:Blaschko:Vedaldi2013}, SUN397 ~\cite{Xiao:Hays:Ehinger:Oliva:Torralba2010}, DTD ~\cite{Cimpoi:Maji:Kokkinos:Mohamed:Vedaldi2014}, EuroSAT~\cite{Helber:Bischke:Dengel:Borth2019}, and UCF101~\cite{Soomro:Zamir:Shah2012}. All datasets have been well-studied in novel-class learning.

\subsection{Experimental Settings}

We compare our S$^2$MN approach with the state-of-the-art approaches on multiple novel classes as follows:
\begin{itemize}
\item \textbf{GET}: A generalized category discovery approach based on VLMs~\cite{Wang:Peng:Xie:Yang:Liu:Cheng2025};
\item \textbf{GMoP}: An open-world prompt-tuning approach based on AUC optimization~\cite{Hua:Xu:Yang:Wang:Bao:Huang2025};
\item \textbf{CMS}: A generalized category discovery approach based on contrastive learning~\cite{Choi:Kang:Cho2024};
\item \textbf{CPL}: A semi-supervised approach based on VLMs and pseudo-labeling~\cite{Zhang:Wei:Liu:Feng2024};
\item \textbf{DeCoOp}: An open-world prompt-tuning approach based on OOD detection~\cite{Zhou:Yang:Shi:Guo:Li2024};
\item \textbf{GRIP}: Another semi-supervised approach via VLMs and pseudo-labeling~\cite{Menghini:Delworth:Bach2023};
\item \textbf{SimGCD}: A generalized category discovery approach based on contrastive learning~\cite{Wen:Zhao:Qi2023};
\item \textbf{PIM}: A generalized category discovery approach based on information theory~\cite{Chiaroni:Dolz:Masud:Mitiche:BenAyed2023};
\end{itemize}

For each benchmark dataset,  we take half of the classes as base classes and the remaining as novel classes as in \cite{Vaze:Han:Vedaldi:Zisserman2022,Zhou:Yang:Loy:Liu2022}.
We randomly select 16 labeled samples per base class for $S_\text{L}$ and 16 unlabeled samples per class from both base and novel classes for $S_\text{U}$. We also take an additional test set over all classes for evaluation.

For our approach, we set parameter $\lambda=0.5$ in Eqn.~\eqref{eq:role_estimation}, and take $k=20$ nearest neighbors for graph construction, and perform alternating optimization for $T=5$ iterations.
For clustering methods, we optimally match the predicted clusters to the ground-truth classes using the Hungarian algorithm~\cite{Kuhn1955} similarly to~\cite{Vaze:Han:Vedaldi:Zisserman2022}. For all compared methods, we take their default parameter settings and some details are reported  in the Appendix.

Following previous studies~\cite{Zhou:Yang:Shi:Guo:Li2024,Wang:Peng:Xie:Yang:Liu:Cheng2025},  we take the ViT-B/16-based CLIP model~\cite{Radford:Kim:Hallacy2021} as the backbone VLM. We adapt CMS, SimGCD, and PIM to VLM following~\cite{Wang:Peng:Xie:Yang:Liu:Cheng2025}, and further implementation details are provided in the Appendix.
We also provide compared methods with textual class names as auxiliary information, as commonly done in previous novel-class learning~\cite{Menghini:Delworth:Bach2023,Zhou:Yang:Shi:Guo:Li2024,Hua:Xu:Yang:Wang:Bao:Huang2025}. All experiments are repeated three times with random seeds $\{1,2,3\}$ as done in prior studies for VLMs~\cite{Zhou:Yang:Loy:Liu2022,Khattak:Rasheed:Maaz:Khan:Khan2023}.

\begin{figure*}[t]
\centering
\includegraphics[width=\textwidth]{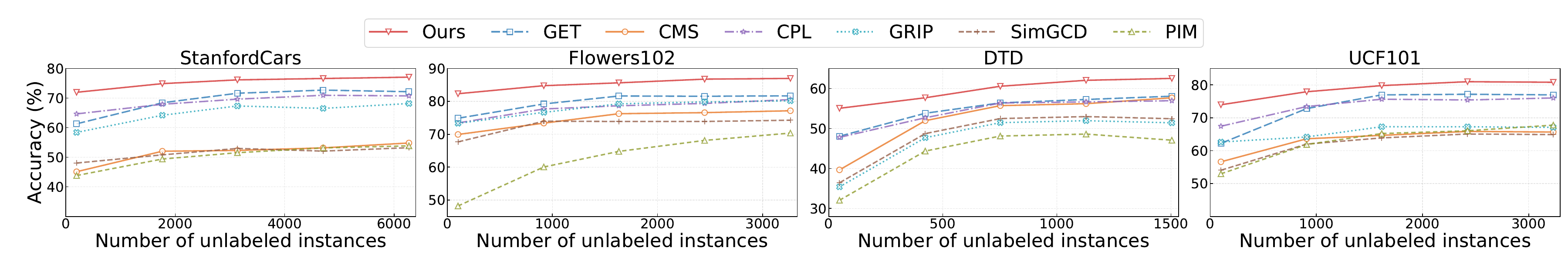}
\caption{Experimental comparisons over different amounts of unlabeled data. The higher the curve, the better the performance. }
\label{fig:exp:unlabeled_size}
\end{figure*}

\begin{figure*}[t]
\centering
\includegraphics[width=\textwidth]{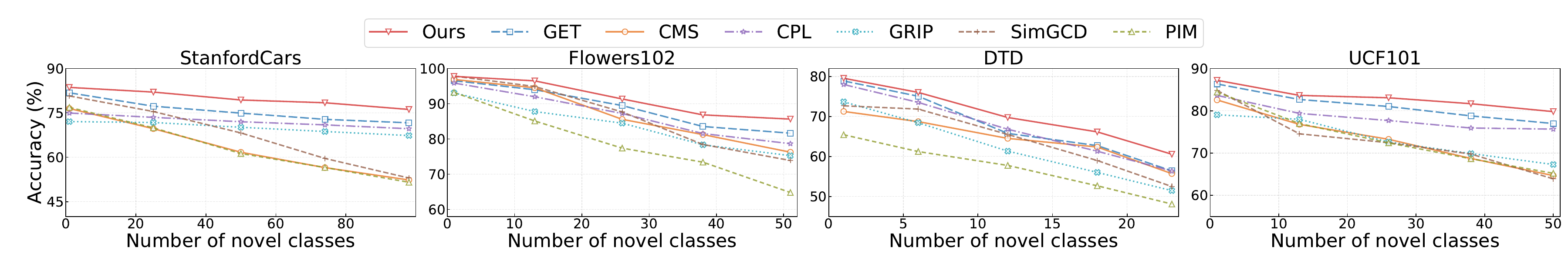}
\caption{Experimental comparisons over different numbers of novel classes. The higher the curve, the better the performance. }
\label{fig:exp:novel_class_number}
\end{figure*}

\subsection{Experimental Comparisons}
We adopt the classification accuracy over all base and novel classes as the evaluation metric as in~\cite{Zhou:Yang:Shi:Guo:Li2024}, and present the average results over three trials in Table~\ref{table:main_results}. It is obvious that our approach achieves better performance than other cluster-based methods, including GET, CMS, SimGCD and PIM. This is partially because these methods require reliable cluster structures from sufficient unlabeled data and non-overlapping decision boundaries among these classes.

Our approach consistently  outperforms CPL and GRIP, which are heavily dependent on accurate pseudo-labels. In comparison, our method avoids assigning uncertain class labels to all unlabeled samples and instead estimates their importance to different models based on structural relations.
Moreover, our approach clearly performs better than GMoP and DeCoOp, since both of them do not exploit information from unlabeled data. These results collectively demonstrate the effectiveness of our approach in leveraging structural information from both unlabeled data and models.

We also evaluate the binary classification accuracy on the discrimination between base and novel classes, as shown in Figure~\ref{pic:comparison:binaryacc}. Our approach achieves better performance than other compared methods on most datasets, except for highly fine-grained Aircraft. A plausible explanation is that our method is more effective at leveraging informative unlabeled samples near the decision boundary.

\subsection{Parameter  and Ablation Analysis}

Figure~\ref{fig:exp:unlabeled_size} shows the experimental comparisons on accuracy against the amount of unlabeled data for different methods. Here, we take four representative datasets, i.e., StanfordCars, Flowers102, DTD and UCF101, while the trends are similar for other datasets.  As can be seen, our approach generally achieves better performance than other compared methods under different amounts of unlabeled data, even for a small number of unlabeled samples (e.g., less than 500). This demonstrates that our method could effectively extract useful structural information from limited unlabeled data.

Figure~\ref{fig:exp:novel_class_number} presents the performance over different numbers of novel classes. It is observable that our approach exhibits a relatively smaller accuracy drop and maintains consistently better performance as the number of novel classes increases. Such robustness stems from the complementary structural information from both data and models, which provides more reliable guidance to discriminate increasing novel classes.

We finally conduct some ablation studies to examine the contributions of the two types of structural information on three datasets due to page limitations, while the trends are similar for other datasets. We first establish a baseline that assigns equal importance weights on all unlabeled samples without any structural information. We then progressively incorporate the model-based and data-based structures to assess their respective contributions and joint effectiveness. 

Table~\ref{tab:ablation} presents the average accuracies over all classes on StanfordCars, Flowers102 and UCF101. We could observe an average improvement of about $2\%$  after incorporating the model-based structure, since the sample-class relationships are beneficial for three distinct models to identify their relevant unlabeled samples. We can also observe an additional improvement from graph-based data structure, which essentially provides complementary information to reduce the negative influence of some individual noisy instances.

\begin{table}[t]
\centering
\begingroup
\renewcommand{\arraystretch}{1.35}
\small % 9pt, scaled to 8.4pt below.
\setlength{\tabcolsep}{4.5pt}
\scalebox{0.933333}{%
\begin{tabular}{@{\hspace{2.5pt}}lccc@{\hspace{2.5pt}}}
\toprule
Method
& StanfordCars
& Flowers102
& UCF101 \\
\midrule
Baseline
& 72.98$\pm$0.39
& 80.12$\pm$0.98
& 76.87$\pm$0.83 \\

$+$ Model-based structure
& 74.72$\pm$0.17
& 83.40$\pm$1.19
& 77.98$\pm$0.55 \\

$+$ Data-based structure
& \textbf{76.16$\pm$0.70}
& \textbf{85.64$\pm$1.51}
& \textbf{79.80$\pm$0.30}\\
\bottomrule
\end{tabular}%
}
\endgroup
\caption{Ablation study of main components for our approach in terms of accuracy (mean$\pm$std).}\label{tab:ablation}
\end{table}

\section{Conclusion} \label{sec:conclusion}

Semi-supervised learning has been an effective strategy to deal with multiple novel classes, by leveraging auxiliary information from unlabeled data.
This work focuses on limited unlabeled data yet with a number of novel classes.  We introduce the $\text{S}^2\text{MN}$, a Structure-aware Semi-supervised approach for Multiple Novel classes. The basic idea is to exploit some structural information from two perspectives: one based on graphs from unlabeled data, and the other based on models. We then integrate structural information into the joint optimization of three distinct models on the basis of a pre-trained vision-language model.  An interesting direction for future work is to generalize our idea to some challenging settings such as streaming data or imbalanced class distributions.

\section*{Acknowledgments}
The authors want to thank the reviewers for their helpful comments and suggestions. This research was supported by National Key R\&D Program of China (2021ZD0112802) and NSFC (62376119). Wei Gao is the corresponding author.

\bibliography{reference}


\onecolumn

\begin{appendix}

\section*{Supplementary Materials}
\setcounter{subsection}{0}
\renewcommand{\thesubsection}{\Alph{subsection}}

\subsection{Convergence Analysis of Importance Optimization}
\label{sec:importance_convergence}
We present the following convergence analysis for the Jacobi iteration in Eqn.~\eqref{eq:role_update}.

\noindent\textbf{Proposition 1.}
\emph{For any $\lambda>0$, the sequence $\{Q^{(r)}\}_{r\geq0}$ generated by
Eqn.~\eqref{eq:role_update} converges to the unique optimizer $Q^\ast$ of
Eqn.~\eqref{eq:role_estimation}. Moreover, for every $R\geq0$,
\begin{equation}
\label{eq:q_linear_convergence}
\|Q^{(R)}-Q^\ast\|_{\max}
\leq
\rho_\infty^R\|Q^{(0)}-Q^\ast\|_{\max},
\end{equation}
where $\|Q\|_{\max}=\max_{i\in[m],\,k\in[3]}|Q_{ik}|$ denotes the
entrywise maximum norm and $\rho_\infty$ is given by
\begin{equation}
\label{eq:contraction_factor}
\rho_\infty
=\max_{i\in[m]}\frac{\lambda d_i}{1+\lambda d_i}<1,
\qquad
d_i=\sum_{j=1}^m W_{ij}.
\end{equation}
}
\noindent\textit{Proof.}
We first stack the row-wise updates in Eqn.~\eqref{eq:role_update} to obtain the following matrix form:
\[
(I+\lambda D)Q^{(r+1)}=\widetilde Q+\lambda WQ^{(r)}.
\]
Notice that $I+\lambda D$ is an invertible diagonal matrix with strictly positive diagonal entries, and it follows that
\begin{equation}
\label{eq:jacobi_matrix_form}
Q^{(r+1)}=(I+\lambda D)^{-1}\widetilde Q
+(I+\lambda D)^{-1}\lambda WQ^{(r)}.
\end{equation}
For simplicity, denote by $A=I+\lambda D$ and $B=A^{-1}\lambda W$. Then, we can rewrite Eqn.~\eqref{eq:jacobi_matrix_form} as
\begin{equation}
\label{eq:jacobi_compact_form}
Q^{(r+1)}=A^{-1}\widetilde Q+BQ^{(r)}.
\end{equation}

Define the mapping $\Psi(Q)=A^{-1}\widetilde Q+BQ$. For any
$Q_1,Q_2\in\mathbb R^{m\times3}$ and every $i\in[m]$ and $k\in[3]$, we have
\[
\bigl|\bigl[\Psi(Q_1)-\Psi(Q_2)\bigr]_{ik}\bigr|
\leq\frac{\lambda d_i}{1+\lambda d_i}\|Q_1-Q_2\|_{\max}
\leq\rho_\infty\|Q_1-Q_2\|_{\max}.
\]
Taking the maximum over $i$ and $k$, it follows that
\begin{equation}
\label{eq:psi_contraction}
\|\Psi(Q_1)-\Psi(Q_2)\|_{\max}
\leq\rho_\infty\|Q_1-Q_2\|_{\max}.
\end{equation}
Notice that $\rho_\infty<1$, and thus $\Psi$ is a contraction. Based on
the Banach fixed-point theorem~\cite{Rudin1976}, the iteration converges
from any initialization to the unique fixed point $Q^\ast$.

From Eqn.~\eqref{eq:jacobi_compact_form} and the definition of the fixed
point, we have
\begin{equation}
\label{eq:fixed_point_form}
Q^\ast=A^{-1}\widetilde Q+BQ^\ast ,  
\end{equation}
and it follows that, by using Eqn.~\eqref{eq:jacobi_compact_form} again
\begin{equation}
\label{eq:fixed_point_error}
Q^{(r+1)}-Q^\ast=B(Q^{(r)}-Q^\ast).
\end{equation}
Based on Eqns.~\eqref{eq:psi_contraction} and
\eqref{eq:fixed_point_error}, we have
\[
\|Q^{(r+1)}-Q^\ast\|_{\max}
\leq\rho_\infty\|Q^{(r)}-Q^\ast\|_{\max}.
\]
Applying the above inequality recursively for
$r\in\{0,1,\ldots,R-1\}$, we obtain
\[
\|Q^{(R)}-Q^\ast\|_{\max}
\leq\rho_\infty^R\|Q^{(0)}-Q^\ast\|_{\max},
\]
which proves Eqn.~\eqref{eq:q_linear_convergence}.

We finally show that $Q^\ast$ is the unique optimizer of
Eqn.~\eqref{eq:role_estimation}. Based on Eqn.~\eqref{eq:fixed_point_form}
and the definitions of $A$ and $B$, we obtain
\[
(I+\lambda D-\lambda W)Q^\ast=\widetilde Q,
\]
which, together with $L=D-W$, gives
\begin{equation}
\label{eq:fixed_point_optimality}
(I+\lambda L)Q^\ast=\widetilde Q.
\end{equation}
From Eqn.~\eqref{eq:role_estimation}, let
$\Phi(Q)=\|Q-\widetilde Q\|_F^2+
\lambda\operatorname{Tr}(Q^\top LQ)$, and the gradient is given by
\[
\nabla\Phi(Q)=2\bigl((I+\lambda L)Q-\widetilde Q\bigr).
\]
From Eqn.~\eqref{eq:fixed_point_optimality}, we have
$\nabla\Phi(Q^\ast)=0$. Notice that $L\succeq0$, and thus
$I+\lambda L\succ0$. Hence, $\Phi$ is strictly convex and $Q^\ast$ is
its unique unconstrained minimizer.

It remains to verify that $Q^\ast$ satisfies the simplex constraint. Since $I+\lambda L$ is a nonsingular matrix, its inverse is
entrywise nonnegative. From Eqn.~\eqref{eq:fixed_point_optimality}, we have
\[
Q^\ast=(I+\lambda L)^{-1}\widetilde Q\geq0
\]
whenever $\widetilde Q\geq0$. 
Let $\bm1_k$ and $\bm0_k$ denote the $k$-dimensional all-ones and all-zeros column vectors, respectively.
From $L\bm1_m=\bm0_m$, we have
$(I+\lambda L)^{-1}\bm1_m=\bm1_m$, and it follows that from 
$\widetilde Q\bm1_3=\bm1_m$
\[
Q^\ast\bm1_3=(I+\lambda L)^{-1}\widetilde Q\bm1_3=\bm1_m.
\]
Therefore, $Q^\ast\in\Delta_3^m$ and is the unique optimizer of
Eqn.~\eqref{eq:role_estimation}.
\hfill$\square$

For the initialization used in our algorithm,
$Q^{(0)}=\widetilde Q$, both $Q^{(0)}$ and $Q^\ast$ lie in
$\Delta_3^m$, and thus
$\|Q^{(0)}-Q^\ast\|_{\max}\leq1$. Consequently,
\begin{equation}
\label{eq:q_apriori_convergence}
\|Q^{(R)}-Q^\ast\|_{\max}\leq\rho_\infty^R.
\end{equation}
To achieve $\|Q^{(R)}-Q^\ast\|_{\max}\leq\epsilon$, it is sufficient to use
\begin{equation}
\label{eq:q_iteration_complexity}
R\geq\frac{\log(1/\epsilon)}{-\log\rho_\infty},
\end{equation}
which gives an iteration complexity of $O(\log(1/\epsilon))$ for fixed
$\lambda$ and graph degrees.

We can further characterize convergence in objective value. Let
$\Phi(Q)=\|Q-\widetilde Q\|_F^2+
\lambda\operatorname{Tr}(Q^\top LQ)$ and
$E^{(R)}=Q^{(R)}-Q^\ast$. The first-order optimality condition gives
\[
\Phi(Q^{(R)})-\Phi(Q^\ast)
=\operatorname{Tr}\!\left((E^{(R)})^\top
(I+\lambda L)E^{(R)}\right).
\]
Since $\lambda_{\max}(L)\leq2d_{\max}$ and
$\|E\|_F^2\leq3m\|E\|_{\max}^2$,
Eqn.~\eqref{eq:q_linear_convergence} implies
\begin{equation}
\label{eq:q_objective_convergence}
\Phi(Q^{(R)})-\Phi(Q^\ast)
\leq
3m(1+2\lambda d_{\max})\rho_\infty^{2R}
\|Q^{(0)}-Q^\ast\|_{\max}^2.
\end{equation}
Thus, the iterate error converges as $O(\rho_\infty^R)$ and the objective gap
converges as $O(\rho_\infty^{2R})$. Equation~\eqref{eq:contraction_factor}
also shows the effect of the hyperparameters: increasing $\lambda$ or the
maximum graph degree makes the worst-case bound more conservative, but the
iteration remains convergent for every finite $\lambda>0$.

Finally, the update preserves feasibility at every iteration because
\[
\bm q_i^{(r+1)}
=\frac{1}{1+\lambda d_i}\widetilde{\bm q}_i+
\sum_j\frac{\lambda W_{ij}}{1+\lambda d_i}\bm q_j^{(r)}
\]
is a convex combination. Therefore, $Q^{(r)}\in\Delta_3^m$ for all $r$ if
$Q^{(0)}\in\Delta_3^m$.

\subsection{Detailed Experimental Settings}
\subsubsection{Datasets.}
\label{sec:datasets}

Following previous studies \cite{Zhou:Yang:Loy:Liu2022}, we conduct our experiments on $11$ widely used benchmarks covering diverse practical scenarios, including 
(i) \emph{generic object classification}: ImageNet~\cite{Deng:Dong:Socher:Li:Li:Li:2009}, Caltech101~\cite{Li:Fergus:Perona2004};
(ii) \emph{fine-grained classification}: OxfordPets~\cite{Parkhi:Vedaldi:Zisserman:Jawahar2012}, StanfordCars~\cite{Krause:Stark:Deng:Fei-Fei2013}, Flowers102~\cite{Nilsback:Zisserman2008}, Food101~\cite{Bossard:Guillaumin:VanGool2014}, Aircraft~\cite{Maji:Rahtu:Kannala:Blaschko:Vedaldi2013};
(iii) \emph{scene recognition}: SUN397~\cite{Xiao:Hays:Ehinger:Oliva:Torralba2010};
(iv) \emph{action recognition}: UCF101~\cite{Soomro:Zamir:Shah2012};
(v) \emph{specialized domains}: DTD~\cite{Cimpoi:Maji:Kokkinos:Mohamed:Vedaldi2014}, EuroSAT~\cite{Helber:Bischke:Dengel:Borth2019}. We provide a brief description as follows:
\begin{itemize}
  \item \textbf{ImageNet}: a large-scale dataset with $1{,}000$ classes, containing about $1.28$M training images and $50$K test images.
  \item \textbf{Caltech101}: an object dataset with $100$ categories, containing $5{,}777$ training images and $2{,}465$ test images.
  \item \textbf{OxfordPets}: a fine-grained pet dataset with $37$ classes, containing $3{,}680$ training images and $3{,}669$ test images.
  \item \textbf{StanfordCars}: a fine-grained car dataset with $196$ classes, containing $8{,}144$ training images and $8{,}041$ test images.
  \item \textbf{Flowers102}: a fine-grained flower dataset with $102$ classes, containing $5{,}726$ training images and $2{,}463$ test images.
  \item \textbf{Food101}: a fine-grained food dataset with $101$ classes, containing $70{,}700$ training images and $30{,}300$ test images.
  \item \textbf{Aircraft}: a fine-grained aircraft dataset with $100$ classes, containing $6{,}667$ training images and $3{,}333$ test images.
  \item \textbf{SUN397}: a scene dataset with $397$ classes, containing $19{,}850$ training images and $19{,}850$ test images.
  \item \textbf{UCF101}: an action dataset with $101$ classes, containing $9{,}537$ training clips and $3{,}783$ test clips.
  \item \textbf{DTD}: a texture dataset with $47$ classes, containing $3{,}948$ training images and $1{,}692$ test images.
  \item \textbf{EuroSAT}: a satellite image dataset with $10$ classes, containing $18{,}900$ training images and $8{,}100$ test images.
\end{itemize}
These datasets have been widely used in previous novel-class learning~\cite{Vaze:Han:Vedaldi:Zisserman2022,Chiaroni:Dolz:Masud:Mitiche:BenAyed2023,Wen:Zhao:Qi2023,Zhou:Yang:Shi:Guo:Li2024,Wang:Peng:Xie:Yang:Liu:Cheng2025}, and we follow the splits of training and test data in~\cite{Zhou:Yang:Loy:Liu2022}.

\subsubsection{Compared methods.}
We compare our approach with state-of-the-art methods from several related problems for novel classes, including
(i) \emph{generalized category discovery}: GET~\cite{Wang:Peng:Xie:Yang:Liu:Cheng2025}, CMS~\cite{Choi:Kang:Cho2024}, SimGCD~\cite{Wen:Zhao:Qi2023} and PIM~\cite{Chiaroni:Dolz:Masud:Mitiche:BenAyed2023};
(ii) \emph{open-world prompt tuning}: GMoP~\cite{Hua:Xu:Yang:Wang:Bao:Huang2025} and DeCoOp~\cite{Zhou:Yang:Shi:Guo:Li2024};
(iii) \emph{semi-supervised prompt tuning}: CPL~\cite{Zhang:Wei:Liu:Feng2024} and GRIP~\cite{Menghini:Delworth:Bach2023}.
Here, we provide a brief description of each compared method as follows:

\begin{itemize}
  \item \textbf{GET}: a VLM-based generalized category discovery method that transfers semantic knowledge to novel classes. It uses visual and textual information to improve the assignment of unlabeled samples.
  \item \textbf{GMoP}: an open-world prompt-tuning method for recognizing base and novel classes. It uses AUC optimization to learn prompts that better separate the two groups.
  \item \textbf{CMS}: a generalized category discovery method based on contrastive mean-shift learning. It learns visual representations for clustering unlabeled samples.
  \item \textbf{CPL}: a semi-supervised prompt-tuning method that learns from labeled and unlabeled data. It generates pseudo-labels for confident unlabeled samples and uses them to update the prompts.
  \item \textbf{DeCoOp}: an open-world prompt-tuning method that combines prompt learning with out-of-distribution detection. It first identifies possible novel samples and then learns prompts for open-world recognition.
  \item \textbf{GRIP}: a semi-supervised prompt-tuning method based on iterative pseudo-labeling. It repeatedly updates the prompts and refines the pseudo-labels of unlabeled samples.
  \item \textbf{SimGCD}: a generalized category discovery method that jointly learns features and class predictions. It uses both labeled and unlabeled samples to discover base and novel classes.
  \item \textbf{PIM}: a generalized category discovery method based on parametric information maximization. It jointly estimates class assignments and optimizes a parametric classifier for base and novel classes.
\end{itemize}
Although originating from different research directions, these methods can handle multiple novel classes and the semi-supervised ones can further learn from mixed unlabeled data containing both base and novel classes. We exclude conventional open-set semi-supervised methods~\cite{Saito:Kim:Saenko2021,Rizve:Kardan:Khan:Khan:Shah2022,Li:Qi:Shi:Gao2023,Xiao:Feng:Tang:Zhao:Li:Chen:Wang2024}, as they treat novel samples as a single class and cannot distinguish multiple novel classes.

\subsubsection{Evaluation protocol.} For each dataset, the
classes are split into base and novel classes following the generalized category
discovery setting~\cite{Vaze:Han:Vedaldi:Zisserman2022}. We sample 16 labeled images per base class for $S_\text{L}$ and 16 unlabeled images per class from both base and novel classes for $S_\text{U}$.  All samples are generated with random seeds from $\{1,2,3\}$, and all
methods are evaluated on the held-out test data containing both base and
novel classes. Notably, our protocol uses substantially fewer unlabeled samples than conventional semi-supervised learning settings, which typically leverage all remaining training images as unlabeled data~\cite{Tarvainen:Valpola2017,Sohn:Berthelot:Carlini:Zhang:Zhang:Raffel:Cubuk:Kurakin:Li2020}.

Let the held-out test set be
$S_{\text{test}}=\{(\x_i,y_i)\}_{i=1}^{N}$, where
$y_i\in\mathcal Y_{\text{b}}\cup\mathcal Y_{\text{n}}$ belongs to either a
base or novel class. Denote by $\hat y_i$ the predicted label of $\x_i$, and our primary metric is the overall accuracy on all test
samples, defined as
\[
\text{Acc}=\frac{1}{N}\sum_{i=1}^{N}
\mathbf{1}[\hat y_i=y_i].
\]

We further evaluate the ability to distinguish base and novel samples using
binary accuracy. Specifically, a prediction is considered correct if the
predicted label and the ground-truth label belong to the same class set, i.e.,
both belong to $\mathcal Y_{\text{b}}$ or both belong to
$\mathcal Y_{\text{n}}$. The binary accuracy is defined as
\[
\text{Binary-Acc}
=\frac{1}{N}\sum_{i=1}^{N}
\mathbf{1}\!\left[
(y_i\in\mathcal Y_{\text{b}}\land \hat y_i\in\mathcal Y_{\text{b}})
\lor
(y_i\in\mathcal Y_{\text{n}}\land \hat y_i\in\mathcal Y_{\text{n}})
\right].
\]

We additionally report the accuracies on the base- and novel-class subsets in the Appendix~\ref{appedix:additional_results}. Let
$I_{\mathrm{b}}=\{i:y_i\in\mathcal Y_{\mathrm{b}}\}$ and
$I_{\mathrm{n}}=\{i:y_i\in\mathcal Y_{\mathrm{n}}\}$, with
$N_{\mathrm{b}}=|I_{\mathrm{b}}|$ and $N_{\mathrm{n}}=|I_{\mathrm{n}}|$.
The base and novel accuracies are defined as
\[
\text{Base-Acc}
=\frac{1}{N_{\mathrm{b}}}\sum_{i\in I_{\mathrm{b}}}
\mathbf{1}[\hat y_i=y_i],
\qquad
\text{Novel-Acc}
=\frac{1}{N_{\mathrm{n}}}\sum_{i\in I_{\mathrm{n}}}
\mathbf{1}[\hat y_i=y_i].
\]
For a fair comparison, all metrics are computed from the same final predictions
over the unified label space
$\mathcal Y_{\mathrm{b}}\cup\mathcal Y_{\mathrm{n}}$. In particular, we do not
use ground-truth information to select separate base or novel branches during
inference.
To evaluate the balanced performance across base and novel classes, we further
report their harmonic mean (HM), defined as
\[
\text{HM}
=\frac{2\,\text{Base-Acc}\cdot\text{Novel-Acc}}
{\text{Base-Acc}+\text{Novel-Acc}}.
\]
A high HM requires the model to perform well on both subsets and penalizes
performance biased a single side.

Following the standard generalized category discovery setting~\cite{Vaze:Han:Vedaldi:Zisserman2022,Wen:Zhao:Qi2023}, clustering-based
methods are given the true number of novel classes
$C_{\text{n}}=|\mathcal Y_{\text{n}}|$. For these methods, we also optimally match
the predicted novel-cluster indices to the ground-truth novel-class labels using
the Hungarian algorithm~\cite{Kuhn1955} as done in previous studies~\cite{Han:Vedaldi:Zisserman2019, Vaze:Han:Vedaldi:Zisserman2022}.

\subsubsection{Backbone.}
We use the ViT-B/16-based CLIP model~\cite{Radford:Kim:Hallacy2021} as the
backbone, whose visual encoder processes images using $16\times16$ patches.
This backbone is widely adopted in VLM-based prompt learning and novel-class
recognition, enabling fair comparisons with prior work~\cite{Zhou:Yang:Loy:Liu2022,Khattak:Rasheed:Maaz:Khan:Khan2023,Menghini:Delworth:Bach2023,Zhang:Wei:Liu:Feng2024,Zhou:Yang:Shi:Guo:Li2024,Hua:Xu:Yang:Wang:Bao:Huang2025}.
The same backbone and image preprocessing are used
across all methods whenever applicable. Input images are resized and cropped to
$224\times224$ and normalized using the CLIP statistics.

\paragraph{Auxiliary information.}
We make the textual names of all base and novel classes available to every
method, without providing any labeled novel samples, following common
practice~\cite{Menghini:Delworth:Bach2023,Zhou:Yang:Shi:Guo:Li2024, Hua:Xu:Yang:Wang:Bao:Huang2025}.
Class-name information is used whenever supported by the compared methods,
with the adaptations and initialization procedures detailed in
Appendix~\ref{app:implementation_details}.

\paragraph{Experimental platform.}
All experiments are implemented in PyTorch 2.7.0 and conducted on a workstation running Ubuntu 24.04 LTS Linux with a single NVIDIA GeForce RTX 4090 GPU. The software environment consists of Python 3.9, CUDA 12.6, and cuDNN 9.5.1. We use the same hardware and software environment for all methods to ensure fair comparisons.

{\renewcommand{\arraystretch}{1.35}
\setlength{\tabcolsep}{4.5pt}
\begin{table*}[t]
\begin{center}
\begingroup
\small % 9pt, scaled to 8.4pt below.
\scalebox{0.933333}{%
\begin{tabular}{lccccccccc}
\toprule
Dataset & Our approach & GET & GMoP & CMS & CPL & DeCoOp & GRIP & SimGCD & PIM \\
\midrule
ImageNet & \textbf{73.98$\pm$0.26} & 72.91$\pm$0.60 & 71.64$\pm$0.17 & 37.40$\pm$0.55 & 73.02$\pm$0.37 & 72.21$\pm$0.39 & 72.46$\pm$0.26 & 45.65$\pm$0.13 & 47.26$\pm$1.35 \\
Caltech101 & \textbf{97.27$\pm$0.52} & 96.47$\pm$0.08 & 96.11$\pm$0.13 & 92.00$\pm$1.14 & 91.41$\pm$4.55 & 95.24$\pm$0.15 & 95.80$\pm$0.87 & 93.69$\pm$0.49 & 97.05$\pm$0.13 \\
OxfordPets & \textbf{93.76$\pm$0.83} & 88.27$\pm$1.27 & 92.50$\pm$0.96 & 77.41$\pm$5.04 & 90.91$\pm$0.37 & 87.70$\pm$0.71 & 92.11$\pm$0.67 & 78.29$\pm$3.44 & 88.29$\pm$0.86 \\
StanfordCars & \textbf{79.59$\pm$1.11} & 77.91$\pm$0.70 & 68.99$\pm$0.80 & 68.74$\pm$1.02 & 70.96$\pm$0.94 & 69.71$\pm$0.13 & 69.74$\pm$1.34 & 74.27$\pm$0.72 & 75.10$\pm$1.25 \\
Flowers102 & 95.06$\pm$1.24 & 95.38$\pm$0.72 & 87.40$\pm$0.86 & 90.60$\pm$2.59 & 89.74$\pm$0.78 & 85.49$\pm$0.38 & 91.29$\pm$0.52 & 94.08$\pm$0.95 & \textbf{96.87$\pm$0.44} \\
Food101 & \textbf{86.97$\pm$0.09} & 85.59$\pm$0.44 & 86.53$\pm$0.18 & 73.50$\pm$1.92 & 85.37$\pm$0.50 & 85.45$\pm$0.09 & 86.19$\pm$0.32 & 72.87$\pm$0.13 & 84.58$\pm$0.21 \\
Aircraft & \textbf{39.80$\pm$0.69} & 39.26$\pm$1.07 & 24.89$\pm$0.30 & 32.75$\pm$1.25 & 25.69$\pm$3.17 & 25.30$\pm$0.42 & 32.69$\pm$1.62 & 32.87$\pm$0.54 & 39.66$\pm$0.40 \\
SUN397 & \textbf{77.40$\pm$0.57} & 76.40$\pm$0.29 & 72.43$\pm$0.65 & 66.09$\pm$1.50 & 76.47$\pm$0.27 & 73.26$\pm$0.07 & 73.05$\pm$0.57 & 76.07$\pm$0.41 & 67.95$\pm$3.18 \\
DTD & \textbf{75.12$\pm$1.02} & 71.45$\pm$2.10 & 52.66$\pm$2.12 & 72.76$\pm$1.16 & 66.20$\pm$1.18 & 56.12$\pm$2.19 & 70.25$\pm$2.21 & 65.39$\pm$1.30 & 68.72$\pm$2.45 \\
EuroSAT & 87.34$\pm$2.24 & 85.89$\pm$1.42 & 67.55$\pm$1.87 & 83.87$\pm$7.43 & 84.98$\pm$3.14 & 61.70$\pm$0.68 & 86.21$\pm$6.22 & 82.60$\pm$3.26 & \textbf{88.41$\pm$2.96} \\
UCF101 & \textbf{84.81$\pm$0.69} & 82.00$\pm$0.89 & 75.94$\pm$0.87 & 77.08$\pm$3.21 & 79.78$\pm$1.43 & 71.34$\pm$0.70 & 80.15$\pm$0.86 & 75.08$\pm$0.99 & 82.59$\pm$0.82 \\
\midrule
Average & \textbf{81.01} & 79.23 & 72.42 & 70.20 & 75.87 & 71.23 & 77.27 & 71.90 & 76.04 \\
\bottomrule
\end{tabular}%
}
\endgroup
\caption{Experimental comparisons of base accuracy (mean$\pm$std) over 11 datasets. The best performance is highlighted in bold.}\label{table:base_results}
\end{center}
\end{table*}
}

\subsection{Implementation Details}
\label{app:implementation_details}

\paragraph{Prompt learning.}
For our approach, the image encoder and text encoder of CLIP are kept
frozen throughout training, and only the prompt-related parameters are updated.
The textual prompt is initialized as ``a photo of a'', with context length
$n_{\text{ctx}}=2$. We use multi-modal prompt learning with prompt depth 9,
where the learnable textual prompts are also projected to the visual branch,
following MaPLe~\cite{Khattak:Rasheed:Maaz:Khan:Khan2023}. For a fair
comparison, we use the same prompt architecture for other compared
prompt-tuning methods whenever applicable.
For training, we apply
random resized crop, random horizontal flip, and CLIP normalization. For
evaluation, we use resize, center crop, and the same normalization, following
the standard preprocessing used for CLIP-based prompt
learning~\cite{Radford:Kim:Hallacy2021,Khattak:Rasheed:Maaz:Khan:Khan2023}.

\paragraph{Model components.}
Our framework consists of three prompt-tuned models: a discriminative model,
a base model, and a novel model. 
Similar to DeCoOp~\cite{Zhou:Yang:Shi:Guo:Li2024}, all three models share a single
frozen CLIP backbone and only maintain their own lightweight prompt parameters.
Thus, the backbone is stored only once, leading to low additional memory
overhead. 

{\renewcommand{\arraystretch}{1.35}
\setlength{\tabcolsep}{4.5pt}
\begin{table*}[t]
\begin{center}
\begingroup
\small % 9pt, scaled to 8.4pt below.
\scalebox{0.933333}{%
\begin{tabular}{lccccccccc}
\toprule
Dataset & Our approach & GET & GMoP & CMS & CPL & DeCoOp & GRIP & SimGCD & PIM \\
\midrule
ImageNet & \textbf{67.10$\pm$0.72} & 57.37$\pm$1.74 & 64.18$\pm$0.02 & 39.00$\pm$0.66 & 65.94$\pm$0.15 & 67.07$\pm$0.42 & 61.10$\pm$0.46 & 22.37$\pm$0.72 & 20.66$\pm$1.20 \\
Caltech101 & \textbf{93.56$\pm$0.38} & 90.72$\pm$1.23 & 89.34$\pm$0.29 & 68.30$\pm$1.97 & 80.83$\pm$1.43 & 93.00$\pm$0.26 & 89.34$\pm$2.66 & 76.54$\pm$1.62 & 79.88$\pm$1.03 \\
OxfordPets & \textbf{92.49$\pm$0.80} & 92.25$\pm$0.50 & 86.96$\pm$1.49 & 67.65$\pm$1.78 & 92.02$\pm$0.94 & 89.96$\pm$0.46 & 80.39$\pm$3.39 & 86.88$\pm$1.12 & 66.60$\pm$2.41 \\
StanfordCars & \textbf{72.76$\pm$0.29} & 65.43$\pm$2.04 & 68.31$\pm$0.68 & 36.05$\pm$2.64 & 68.33$\pm$0.82 & 69.39$\pm$0.09 & 64.96$\pm$3.97 & 31.90$\pm$2.06 & 28.22$\pm$1.54 \\
Flowers102 & \textbf{78.60$\pm$1.83} & 71.36$\pm$2.19 & 70.94$\pm$0.39 & 65.54$\pm$3.32 & 70.38$\pm$4.07 & 73.87$\pm$0.22 & 63.29$\pm$1.09 & 58.81$\pm$1.99 & 40.84$\pm$1.67 \\
Food101 & \textbf{86.41$\pm$0.30} & 86.34$\pm$0.52 & 84.91$\pm$0.19 & 43.26$\pm$0.13 & 79.19$\pm$1.10 & 86.30$\pm$0.07 & 84.91$\pm$0.87 & 63.32$\pm$4.79 & 53.11$\pm$1.73 \\
Aircraft & 26.64$\pm$1.01 & 24.94$\pm$6.58 & 26.67$\pm$0.58 & 25.79$\pm$1.14 & \textbf{28.67$\pm$0.50} & 25.30$\pm$0.28 & 12.57$\pm$5.19 & 11.74$\pm$0.77 & 15.29$\pm$0.69 \\
SUN397 & \textbf{66.89$\pm$0.68} & 62.06$\pm$0.78 & 60.42$\pm$0.59 & 44.53$\pm$2.17 & 65.64$\pm$0.45 & 65.42$\pm$0.05 & 61.74$\pm$0.86 & 17.25$\pm$1.97 & 10.91$\pm$3.75 \\
DTD & 45.37$\pm$3.40 & 40.69$\pm$2.48 & 42.03$\pm$1.21 & 37.92$\pm$3.49 & 46.11$\pm$2.10 & \textbf{48.17$\pm$1.65} & 31.85$\pm$4.84 & 39.01$\pm$4.80 & 26.60$\pm$2.78 \\
EuroSAT & \textbf{75.71$\pm$2.32} & 68.71$\pm$5.71 & 38.75$\pm$5.55 & 42.64$\pm$5.28 & 75.67$\pm$6.32 & 64.02$\pm$0.44 & 42.05$\pm$4.90 & 22.37$\pm$7.21 & 72.66$\pm$7.64 \\
UCF101 & \textbf{74.56$\pm$0.13} & 71.73$\pm$1.78 & 66.82$\pm$0.37 & 51.69$\pm$5.12 & 71.35$\pm$1.79 & 72.96$\pm$0.46 & 53.84$\pm$1.92 & 52.19$\pm$5.64 & 47.05$\pm$2.42 \\
\midrule
Average & \textbf{70.92} & 66.51 & 63.58 & 47.49 & 67.65 & 68.68 & 58.73 & 43.85 & 41.98 \\
\bottomrule
\end{tabular}%
}
\endgroup
\caption{Experimental comparisons of novel accuracy (mean$\pm$std) over 11 datasets. The best performance is highlighted in bold.}\label{table:novel_results}
\end{center}
\end{table*}
}

\paragraph{Initialization.}
Before iterative training, we perform a warm-up stage to initialize the three
models. Inspired by non-negative positive--unlabeled
learning~\cite{Kiryo:Niu:duPlessis:Sugiyama2017}, we initialize the
discriminative model using the following standard PU objective:
\begin{equation*}
\mathcal L_{\text{init}}^{\text{d}}(S_\text{L},S_\text{U};f_\text{d})
\!=-\frac{\widehat\pi}{|S_\text{L}|}
\sum_{\x\in S_\text{L}}\log f_{\text{d},\text{b}}(\x)
+\left[
-\frac{1}{|S_\text{U}|}\sum_{\x\in S_\text{U}}\log f_{\text{d},\text{n}}(\x)
+\frac{\widehat\pi}{|S_\text{L}|}
\sum_{\x\in S_\text{L}}\log f_{\text{d},\text{n}}(\x)
\right]_+ .
\end{equation*}
Here, $[a]_+=\max(a,0)$, and $\widehat\pi$ denotes the proportion of base
samples in the unlabeled set, estimated using the best-bin
estimator~\cite{Garg:Wu:Smola:Balakrishnan:Lipton2021}.
We also initialize the novel model using labeled data and cross-entropy loss
over base classes, as previous studies on base-to-novel generalization show that
learning prompts on base classes can also improve performance on novel
classes~\cite{Zhou:Yang:Loy:Liu2022,Khattak:Rasheed:Maaz:Khan:Khan2023}.

\paragraph{Graph construction.}
To refine role estimation, we construct a nearest-neighbor graph using the
zero-shot CLIP predictions over all base and novel classes. Specifically, each
unlabeled sample $\x_i^\text{U}$ is represented by
\[
\bm r_i=
\left[
p_{\mathrm{CLIP}}(y\mid \x_i^\text{U})
\right]_{y\in\Y_{\mathrm{b}}\cup\Y_{\mathrm{n}}}
\in\mathbb{R}^{|\Y_{\mathrm{b}}|+|\Y_{\mathrm{n}}|},
\]
where $p_{\mathrm{CLIP}}(y\mid \x_i^\text{U})$ is the zero-shot CLIP
probability defined in Eqn.~\eqref{eq:vlm_prediction}. Compared with raw image
features, this probability vector captures richer class-level semantic
information.

\begin{figure*}[t!]
\includegraphics[width=7in]{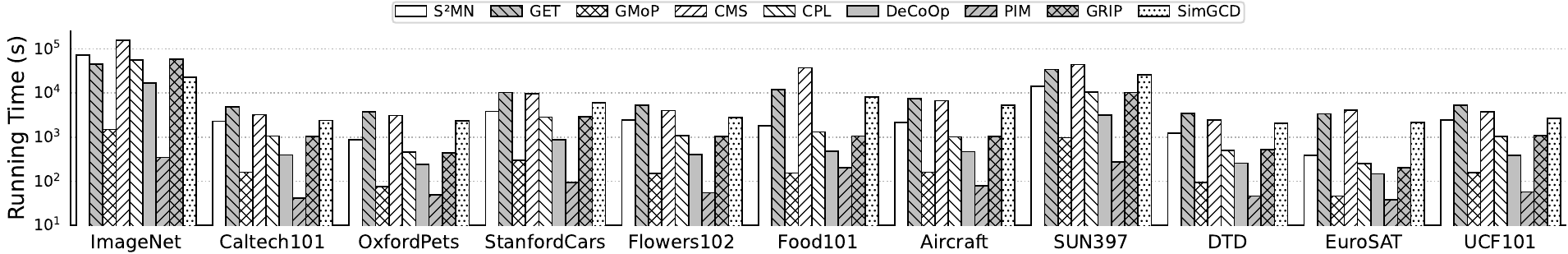}
\caption{Experimental comparisons of training time for different methods.}
\label{pic:comparison:time}
\end{figure*}

\paragraph{Optimization.}
All three prompt-tuned models are optimized using SGD with momentum 0.9 and weight decay
$5\times10^{-4}$. The learning rate is set to 0.0035, with one warm-up epoch at
learning rate $10^{-5}$, followed by cosine annealing. In each iterative round,
the discriminative model is trained for 5 epochs, the base model for 10 epochs, and
each novel model for 5 epochs. The discriminative model uses labeled batch size 16 and
unlabeled batch size 64. The classification models use batch size 4 for both
training and unlabeled inference. 

\paragraph{Further discussion.}
This work focuses on exploiting structural information to identify the unlabeled samples most relevant to each of the three models. For each model, we only use basic self-training techniques, as commonly adopted in GRIP and CPL~\cite{Menghini:Delworth:Bach2023,Zhang:Wei:Liu:Feng2024}. More
advanced techniques, such as teacher--student learning~\cite{Tarvainen:Valpola2017}, knowledge distillation~\cite{Zhao:Han2021}, strong data augmentation with consistency regularization~\cite{Sohn:Berthelot:Carlini:Zhang:Zhang:Raffel:Cubuk:Kurakin:Li2020},
and class-imbalance handling~\cite{Ding:Liu:Zhang2018}, may further improve classification performance. We leave their integration into our approach for future work.

\paragraph{Implementation details of compared methods.}
We adapt CMS, SimGCD, and PIM to the common CLIP backbone.
For CMS and SimGCD, we fine-tune the last visual block and method-specific
heads, following~\cite{Wang:Peng:Xie:Yang:Liu:Cheng2025}.
For PIM, we train the parametric partitioner on CLIP image
features~\cite{Chiaroni:Dolz:Masud:Mitiche:BenAyed2023}.
We initialize the classifiers of SimGCD and PIM with CLIP text embeddings
of all base and novel class names, while CMS retains visual clustering
without textual initialization. We use the same data splits and the default
hyperparameters of each compared method, as no validation set is available.

Since GMoP is originally
optimized for the threshold-free OpenworldAUC metric, we adapt it to our
classification metrics by following DeCoOp~\cite{Zhou:Yang:Shi:Guo:Li2024}:
we first estimate a base--novel decision threshold from the training scores
using Otsu's method~\cite{Otsu1979}, and then produce predictions over the
union of all base and novel classes. For GRIP and
CPL~\cite{Menghini:Delworth:Bach2023,Zhang:Wei:Liu:Feng2024}, we assign
pseudo-labels over all base and novel classes during self-training, rather
than restricting pseudo-labeling to the base classes with labeled training
data.
{\renewcommand{\arraystretch}{1.35}
\setlength{\tabcolsep}{4.5pt}
\begin{table*}[t]
\begin{center}
\begingroup
\small % 9pt, scaled to 8.4pt below.
\scalebox{0.933333}{%
\begin{tabular}{lccccccccc}
\toprule
Dataset & Our approach & GET & GMoP & CMS & CPL & DeCoOp & GRIP & SimGCD & PIM \\
\midrule
ImageNet & \textbf{70.37$\pm$0.32} & 64.20$\pm$0.97 & 67.71$\pm$0.08 & 38.18$\pm$0.60 & 69.30$\pm$0.16 & 69.54$\pm$0.06 & 66.30$\pm$0.31 & 30.02$\pm$0.65 & 28.72$\pm$0.88 \\
Caltech101 & \textbf{95.38$\pm$0.44} & 93.50$\pm$0.64 & 92.60$\pm$0.21 & 78.39$\pm$1.55 & 85.73$\pm$1.22 & 94.11$\pm$0.06 & 92.43$\pm$1.12 & 84.24$\pm$0.81 & 87.63$\pm$0.57 \\
OxfordPets & \textbf{93.11$\pm$0.10} & 90.21$\pm$0.59 & 89.64$\pm$0.73 & 72.13$\pm$2.18 & 91.46$\pm$0.63 & 88.81$\pm$0.59 & 85.83$\pm$2.11 & 82.32$\pm$1.54 & 75.90$\pm$1.37 \\
StanfordCars & \textbf{76.02$\pm$0.67} & 71.12$\pm$1.46 & 68.65$\pm$0.45 & 47.27$\pm$2.49 & 69.61$\pm$0.14 & 69.55$\pm$0.11 & 67.20$\pm$1.88 & 44.62$\pm$2.12 & 41.00$\pm$1.46 \\
Flowers102 & \textbf{86.05$\pm$1.54} & 81.63$\pm$1.68 & 78.31$\pm$0.19 & 75.98$\pm$1.54 & 78.84$\pm$2.35 & 79.26$\pm$0.29 & 74.75$\pm$0.93 & 72.36$\pm$1.24 & 57.44$\pm$1.57 \\
Food101 & \textbf{86.69$\pm$0.18} & 85.96$\pm$0.09 & 85.71$\pm$0.08 & 54.46$\pm$0.49 & 82.16$\pm$0.68 & 85.87$\pm$0.08 & 85.55$\pm$0.59 & 67.69$\pm$2.74 & 65.23$\pm$1.27 \\
Aircraft & \textbf{31.91$\pm$0.54} & 30.24$\pm$5.09 & 25.75$\pm$0.31 & 28.83$\pm$0.54 & 27.03$\pm$1.72 & 25.30$\pm$0.35 & 17.68$\pm$5.65 & 17.28$\pm$0.78 & 22.07$\pm$0.74 \\
SUN397 & \textbf{71.76$\pm$0.25} & 68.49$\pm$0.45 & 65.88$\pm$0.11 & 53.17$\pm$1.14 & 70.64$\pm$0.15 & 69.12$\pm$0.06 & 66.92$\pm$0.59 & 28.08$\pm$2.60 & 18.57$\pm$5.65 \\
DTD & \textbf{56.53$\pm$2.73} & 51.80$\pm$1.61 & 46.71$\pm$0.10 & 49.77$\pm$2.73 & 54.33$\pm$1.19 & 51.83$\pm$1.60 & 43.64$\pm$4.39 & 48.72$\pm$3.71 & 38.26$\pm$2.45 \\
EuroSAT & \textbf{81.09$\pm$1.83} & 76.24$\pm$3.22 & 49.06$\pm$4.47 & 56.31$\pm$4.87 & 80.00$\pm$4.65 & 62.84$\pm$0.56 & 56.47$\pm$5.37 & 34.89$\pm$9.35 & 79.70$\pm$5.85 \\
UCF101 & \textbf{79.35$\pm$0.24} & 76.51$\pm$0.88 & 71.08$\pm$0.25 & 61.70$\pm$2.67 & 75.32$\pm$1.26 & 72.14$\pm$0.58 & 64.39$\pm$1.18 & 61.46$\pm$4.00 & 59.91$\pm$1.74 \\
\midrule
Average & \textbf{75.30} & 71.81 & 67.37 & 56.02 & 71.31 & 69.85 & 65.56 & 51.97 & 52.22 \\
\bottomrule
\end{tabular}%
}
\endgroup
\caption{Experimental comparisons of HM accuracy (mean$\pm$std) over 11 datasets. The best performance is highlighted in bold.}\label{table:hm_results}
\end{center}
\end{table*}
}

\begin{figure*}[t!]
\includegraphics[width=7in]{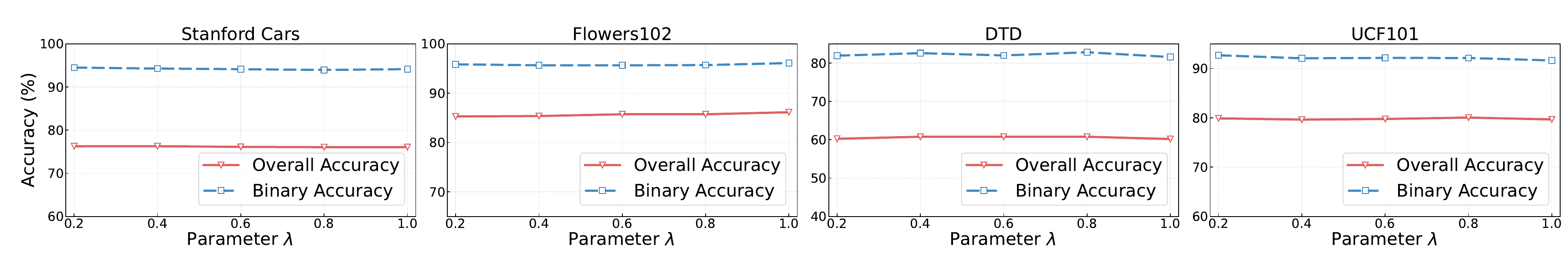}
\caption{Sensitivity analysis of parameter $\lambda$ .}
\label{pic:lambda}
\end{figure*}

\subsection{Additional Experimental Results} \label{appedix:additional_results}
Following previous studies~\cite{Vaze:Han:Vedaldi:Zisserman2022,Zhou:Yang:Shi:Guo:Li2024},
we further evaluate all methods using base-class accuracy, novel-class accuracy,
and their harmonic mean (HM). As shown in
Tables~\ref{table:base_results} and~\ref{table:novel_results}, our approach
achieves better base and novel accuracy on the majority of datasets.
The HM results in Table~\ref{table:hm_results} further show that our approach
maintains a better balance between recognizing base and novel classes.

Figure~\ref{pic:comparison:time} compares the training time of different
methods. PIM, GMoP, and DeCoOp are generally faster because they use relatively lightweight optimization procedures. Our approach has a running
time comparable to GET: although it iteratively updates three role-specific
models, they share a frozen backbone and only their lightweight prompts are optimized.
We further analyze the influence of the trade-off parameter $\lambda$. As
shown in Figure~\ref{pic:lambda}, our approach is relatively insensitive to
its value and performs well over a broad range of $\lambda\in[0.2,1.0]$,
demonstrating its robustness to the choice of this hyperparameter.

\end{appendix}
\end{document}